\documentclass[10pt,twocolumn,letterpaper]{article}

\usepackage[pagenumbers]{cvpr} %
\usepackage[T1]{fontenc} %

\usepackage{cuted} %

\usepackage{currfile} %

\usepackage{caption} %
\usepackage{multirow}
\newcommand{\bacc}{bAcc}
\newcommand{\Plot}{\textsc{Plot}}
\newcommand{\District}{\textsc{District}}
\newcommand{\FOR}{\textsc{For}}
\newcommand{\cmark}{$\checkmark$}
\newcommand{\noise}[1]{\textcolor{gray}{#1}}  %

\usepackage{enumitem}
\usepackage{array}  %

\definecolor{cvprblue}{rgb}{0.21,0.49,0.74}
\usepackage[pagebackref,breaklinks,colorlinks,allcolors=cvprblue]{hyperref}

\def\paperID{*****}
\def\confName{}
\def\confYear{}

\title{Robust Tree Species Classification from Point Clouds\\
with Multi-View Density Projections and a Vision Foundation Model}

\author{
Maksymilian Kulicki\\
{\small IDEAS Research Institute}\\
{\small IPPT PAN}\\
{\tt\small maksymilian.kulicki@ideas.edu.pl}
\and
Maciej Wielgosz\\
{\small IDEAS Research Institute}\\
{\small NIBIO}
\and
Grzegorz Krok\\
{\small IDEAS Research Institute}
\and
Janusz Będkowski\\
{\small IPPT PAN}
\and
Krzysztof Stereńczak\\
{\small Forest Research Institute (IBL)}
}

\begin{document}
\twocolumn[{\renewcommand\twocolumn[1][]{#1}\maketitle
\vspace*{-32pt} %
\begin{center}
  \centering
  \captionsetup{type=figure}
  \includegraphics[width=\textwidth]{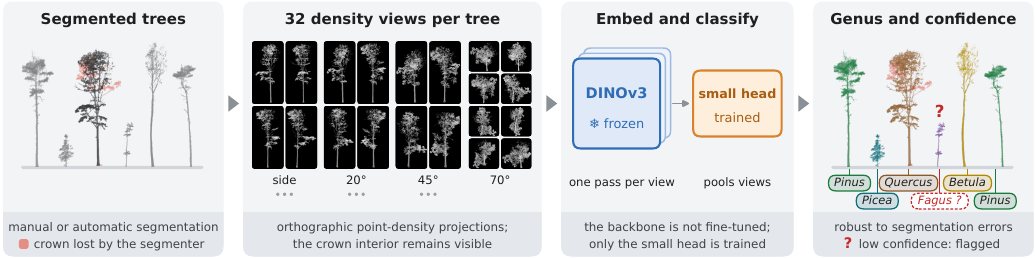}
  \captionof{figure}{Overview. Each segmented tree of a laser-scanned plot is rendered into 32 density
  images that keep the crown interior visible (20 shown), every image is embedded once by a frozen DINOv3
  model, and only a small head that pools the views is trained. Accuracy on detected trees changes little when
  the segments come from an automatic segmenter, and low-confidence predictions are flagged. Trees and predictions are
  real examples from one plot; the \emph{Quercus} is shown as cut out by an automatic segmenter.}
  \label{fig:teaser}
\end{center}
}]
\begin{abstract}
Tree species classification from laser scans is a key step towards automated forest inventories.
Current methods train 3D point-cloud networks or fine-tune 2D networks on renderings of the trees.
We show that a frozen vision foundation model can replace them. Each segmented tree is rendered into
32 orthographic density images in which the inner structure of the crown stays visible. Each image
is embedded once by a frozen DINOv3 model, and only a small head that pools the views is trained. A
single head matches the best published result on the FOR-species20K test set (85\% overall
accuracy), and three heads with intermediate-layer features reach 87\%, the highest on the
leaderboard. On TreeScanPL, hand-segmented trees from Polish forest plots, the classifier
outperforms 2D and 3D networks fine-tuned on the same trees. Training is light: after one embedding
pass a head trains in about a minute, against 12 to over 150 GPU-hours for the fine-tuned methods.
The smaller ViT-L, with 0.3B instead of 6.7B parameters, loses at most 3.4 balanced-accuracy points.
On trees detected by automatic segmentation models, accuracy drops by only 0.6--3.1 points, and the
classifier's confidence identifies unreliable predictions. The recipe also transfers to other
types of objects. It is competitive with frozen 3D networks on ScanObjectNN and ModelNet40, while
ReCon, a leading network there, is 22 points below ours on trees. Frozen image foundation models
are thus a strong and inexpensive alternative for classifying complex natural objects in point
clouds.
\end{abstract}

\section{Introduction}
\label{sec:intro}

Forest inventories, biodiversity monitoring and carbon accounting need the species of individual
trees. Terrestrial and mobile laser scanners record whole plots routinely, and splitting a scan into
trees is increasingly
automatic~\cite{wielgosz2024segmentanytree,henrich2024treelearn,xiang2025forestformer3d}. Naming the
species of each segmented tree remains hard: species differ in fine crown structure, and labelled
trees are scarce, because every label requires a field inventory matched to the scan.

Point clouds are classified by three families of methods. Point-based
networks~\cite{qi2017pointnetpp,wang2019dgcnn,wu2024ptv3} process a subsample of the points,
voxel-based networks~\cite{maturana2015voxnet,choy2019minkowski} apply 3D convolutions to an
occupancy grid, and multi-view methods~\cite{su2015mvcnn,goyal2021simpleview} render the object
into images for a 2D network. For trees the multi-view family leads: in the FOR-species20K benchmark
image-based methods outperformed point-based ones~\cite{puliti2025forspecies}, and the best
published results fine-tune 2D networks on
renderings~\cite{korkeala2026normalview,lee2027threelidars}. Two properties make this family
attractive. It inherits image models pretrained on more than a billion
images~\cite{simeoni2025dinov3}, whereas 3D pretraining data are orders of magnitude smaller, and an
image keeps detail that is lost when a tree of tens of thousands of points is subsampled to a few
thousand. Current multi-view methods nevertheless train their networks for each dataset, with
ensembles that take more than a hundred GPU-hours~\cite{lee2027threelidars}.

We ask whether this training is needed. We render each segmented tree into 32 orthographic
\emph{density} images, which, unlike depth or surface renderings, show the interior of the porous
crown, embed each image once with a frozen DINOv3 model~\cite{simeoni2025dinov3}, and train only a
small head that pools the views (\cref{fig:teaser}). Our contributions are:
\begin{itemize}[leftmargin=*,itemsep=1pt,topsep=2pt]
  \item \textbf{Accuracy without fine-tuning.} A single head matches the best published result on
        the hidden FOR-species20K test set (85\% OA), and with intermediate-layer features and three
        seeds it reaches 87\%, the highest on the leaderboard. On TreeScanPL the classifier
        outperforms a multi-view network and a 3D network fine-tuned on the same trees.
  \item \textbf{Robustness to real segmentation.} When manual segments are replaced by those of
        three automatic segmenters, accuracy on detected trees drops by 0.6--3.1 points, and
        training on predicted segments recovers most of the loss. A suitable confidence score is
        reliable enough to act on: the more confident half of the trees is classified at least
        99.6\% correctly, on manual and on predicted segments.
  \item \textbf{What matters.} Backbone size and the choice of views matter most. Density images
        beat surface renderings by 6--11 points on trees, and the ranking reverses on solid
        objects, where the same recipe is competitive with frozen 3D networks on ScanObjectNN and
        ModelNet40.
  \item \textbf{Low cost.} Each tree is embedded once and a head trains in about a minute. The
        smaller backbones suit restricted compute: in small batches ViT-H+ and ViT-L embed with less
        than 4\,GB of GPU memory and lose at most 1.9 and 3.4 balanced-accuracy points against ViT-7B.
\end{itemize}

\section{Related work}
\label{sec:related}

\paragraph{Tree species from laser scans.}
Early work classified single trees from structural features or from projections fed to
CNNs~\cite{zou2017tree,seidel2021predicting,allen2023mediterranean}. FOR-species20K~\cite{puliti2025forspecies}
made methods comparable across sensors and countries; in its benchmark, CNNs on multi-view
projections outperformed point-cloud networks, and the best published results still fine-tune 2D
networks on renderings: YOLOv11 on normal-vector projections~\cite{korkeala2026normalview} and three
ConvNeXtV2 on depth, density and height images~\cite{lee2027threelidars}. Saliency maps show that
such models rely mostly on the crown and its fine branches~\cite{straker2025xai}. Self-supervised
pretraining on forest point clouds~\cite{rizaldy2025hierarchical}, including the 3D foundation model
ForPT~\cite{yue2026forpt}, reaches the image-based methods only after fine-tuning. Without labels,
trees have been grouped by 3D shape descriptors~\cite{kohek2026community} or by frozen CLIP and
DINOv2 features of depth views~\cite{zhou2026treeclip}. We instead train a classifier on frozen
features, evaluate it in a new region, and test it on automatically segmented trees.

\paragraph{Image models for 3D recognition.}
Multi-view CNNs classify rendered views of a shape and pool
them~\cite{su2015mvcnn,goyal2021simpleview}. PointCLIP~\cite{zhang2022pointclip,zhu2023pointclipv2}
and CLIP2Point~\cite{huang2023clip2point} feed depth maps of point clouds to CLIP,
P2P~\cite{wang2022p2p} learns to colour the projections and tunes only the normalisation layers of
the image model, and ACT~\cite{dong2023act} and ReCon~\cite{qi2023recon} use image models as
teachers for 3D pretraining. These methods target solid objects and render their surfaces; for
porous tree crowns we find density images, which show the interior, to work better.

\paragraph{Vision foundation models.}
Self-supervised ViTs~\cite{dosovitskiy2021vit} trained by self-distillation give features that
transfer to many tasks with the backbone frozen~\cite{caron2021dino,oquab2024dinov2}.
DINOv3~\cite{simeoni2025dinov3} scales this to a 7B-parameter model and distils it into smaller ViTs,
and probing studies show that such models encode 3D structure~\cite{elbanani2024probe3d,man2024lexicon3d}.
We use the DINOv3 family from ViT-S to ViT-7B.

\paragraph{Segmentation errors and reliability.}
Individual trees are segmented by learned models such as SegmentAnyTree~\cite{wielgosz2024segmentanytree},
TreeLearn~\cite{henrich2024treelearn} and ForestFormer3D~\cite{xiang2025forestformer3d}, or by
rule-based tools such as Arbor~\cite{arbor}, yet species classifiers are usually trained and evaluated on reference segments.
We measure the loss on predicted segments of the same trees. To decide which predictions can be
trusted, we compare standard scores, softmax confidence~\cite{hendrycks2017baseline}, Monte Carlo
dropout~\cite{gal2016dropout}, deep ensembles~\cite{lakshminarayanan2017ensembles} and disagreement
between subsets of views, akin to test-time augmentation~\cite{ayhan2018tta}, by selective
classification~\cite{geifman2017selective}.

\section{Method}
\label{sec:method}

\begin{figure*}[t]
  \centering
  \includegraphics[width=\linewidth]{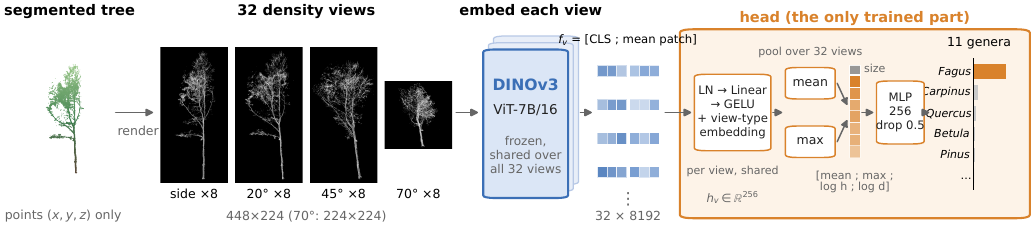}
  \caption{Architecture. Each of the 32 density views is embedded by the frozen backbone (CLS and mean
  patch token); the head, the only trained part, projects the views, adds a view-type embedding, pools
  them by mean and max, appends log height and crown diameter and classifies the genus.}
  \label{fig:arch}
\end{figure*}

\begin{figure}[t]
  \centering
  \includegraphics[width=\linewidth]{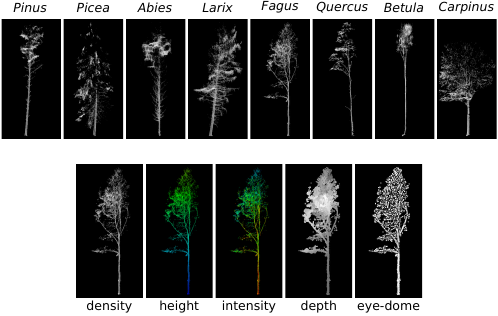}
  \caption{What the model sees. Top: the side view ($448{\times}224$) of the median-height tree of
  eight genera. Bottom: one view of a \emph{Fagus} in the pixel encodings of \cref{sec:ablation};
  density is the final choice, height and intensity colour it, depth and eye-dome lighting show the
  nearest surface only.}
  \label{fig:views}
\end{figure}

The input is one segmented tree, a set of 3D points voxelised to 2\,cm; the final model uses coordinates only.
The tree is rendered into $V$ images, each image is embedded by a frozen backbone, and a small head
maps the $V$ embeddings and two size scalars to class probabilities (\cref{fig:arch}). Only the head is trained: features are cached once per rendering and backbone configuration,
then reused across head experiments.

\paragraph{Density images.}
For a viewing direction we project the points orthographically and count the points per pixel,
$c(u)$; the pixel value is $\log(1 + c(u)) / \max_{u'} \log(1 + c(u'))$, grey on black, with a small
dilation that fills single-pixel holes. The image is an ``x-ray'' of the tree: points at every depth
contribute, so the inner crown and the stem behind the foliage stay visible (\cref{fig:views}). Each
view is scaled to fit the tree; size enters the head as the log height and log crown diameter of
the segment.

\paragraph{Views.}
32 views of four types: 8 side views at azimuths $0^\circ, 22.5^\circ, \dots, 157.5^\circ$ (a density
image from $a + 180^\circ$ is the mirror image of the one from $a$), and three rings of 8 views
looking down at $20^\circ$, $45^\circ$ and $70^\circ$, every $45^\circ$. Side and oblique views are
$448{\times}224$ (portrait), the $70^\circ$ views $224{\times}224$. Candidate layouts are drawn from a cached view bank; raw counts at $1344{\times}672$ are
block-summed to obtain lower resolutions without re-rendering.

\paragraph{Embedding.}
Each view is replicated to three channels and passed through frozen DINOv3~\cite{simeoni2025dinov3}
(patch 16, bfloat16). The view feature $f_v$ is the CLS token concatenated with the mean patch token.

\paragraph{Head.}
\label{sec:head-method}
Each view feature is projected by a shared layer and tagged with a learned embedding of its view
type $t(v) \in \{\text{side}, 20^\circ, 45^\circ, 70^\circ\}$, the views are pooled by mean and
max~\cite{zaheer2017deepsets}, and a two-layer MLP classifies the pooled vector with the size
scalars $s$:
\begin{equation}
\begin{aligned}
  h_v &= \mathrm{GELU}\big(W\,\mathrm{LN}(f_v)\big) + e_{t(v)}, \\
  \hat{y} &= \mathrm{MLP}\big([\,\mathrm{mean}_v h_v ; \max_v h_v ; s\,]\big),
\end{aligned}
\end{equation}
with $h_v \in \mathbb{R}^{256}$ and dropout 0.5. Pooling is invariant to view order; sampling multiple azimuths reduces sensitivity to tree rotation. Training: AdamW~\cite{loshchilov2019adamw}, lr $10^{-4}$, weight decay
0.05, batch 256, 300 epochs with a cosine schedule, label smoothing 0.1, class weights
$\propto 1/\sqrt{\text{frequency}}$, last epoch (no validation-based selection). A fold trains in
seconds (ViT-L) to a minute (ViT-7B) on one GPU. The code will be released upon publication.

\section{Results}
\label{sec:experiments}

\paragraph{Data and protocol.}
\emph{TreeScanPL10K}~\cite{sterenczak2026treescanpl} (hereafter TreeScanPL) holds terrestrial laser scans (TLS) of 272
circular plots of 500\,m$^2$ in six forest districts in Poland, recorded in 2015--2016 with FARO Focus
3D X130 and Trimble TX5 phase-shift scanners from four positions per plot (4\,mm point spacing at
10\,m). The trees are segmented by hand and labelled by matching them to a field inventory; we classify by genus the 6,805 trees
completely inside their plot from the 11 genera with at least 30 trees, from \emph{Pinus} (3,582) to
\emph{Acer} (60). \emph{FOR-species20K}~\cite{puliti2025forspecies}, which we classify by species, holds 33
species scanned by TLS, MLS and ULS in many countries; its test set (2,255 trees) is hidden behind a leaderboard. Our
own evaluations are cross-validations that average three seeds:
\begin{itemize}[leftmargin=*,itemsep=0pt,topsep=2pt]
  \item \Plot: TreeScanPL, 5 folds of whole plots, i.e.\ new plots in known districts;
  \item \District: TreeScanPL, leave one district out, i.e.\ a new region;
  \item \FOR: FOR-species20K development set, 5 stratified folds (17,663 trees, without 44 Polish
        trees that may overlap TreeScanPL).
\end{itemize}
Classes are imbalanced, so we report balanced accuracy (\bacc, mean per-class recall) first and
overall accuracy (OA) second, in percent; benchmarks run by others are reported in their own metrics.
Seed differences are below one point, which we treat as noise. Unless stated otherwise the model is
the one of \cref{sec:method}: 32 density views at $448{\times}224$, the last block of DINOv3, one
head, one seed per run. These settings were selected on the TreeScanPL plot folds and confirmed on
all three evaluations, so the \Plot{} numbers may be slightly optimistic.

\subsection{Main results}
\label{sec:results}

\begin{table*}[t]
  \centering
  \footnotesize
  \setlength{\tabcolsep}{4pt}
  \begin{tabular}{lrcccccccccrr}
    \toprule
    & & \multicolumn{2}{c}{\Plot} & \multicolumn{2}{c}{\District} & \multicolumn{2}{c}{\FOR, CV} & \FOR, test & Espoo & & \multicolumn{2}{c}{A100} \\
    \cmidrule(lr){3-4} \cmidrule(lr){5-6} \cmidrule(lr){7-8} \cmidrule(lr){9-9} \cmidrule(lr){10-10} \cmidrule(lr){12-13}
    backbone & params & \bacc & OA & \bacc & OA & \bacc & OA & OA & OA & & trees/s & GB \\
    \midrule
    ViT-S/16 & 21M & 72.8 & 89.3 & 53.3 & 77.1 & 84.4 & 85.4 & -- & -- & & 56 & 1.5 \\
    ViT-B/16 & 86M & 74.0 & 90.5 & 55.4 & 78.7 & 84.7 & 86.7 & -- & -- & & 42 & 2.9 \\
    ViT-L/16 & 300M & 75.1 & 90.8 & 56.2 & 79.5 & 85.9 & 87.6 & 84 & 95.1 & & 15 & 4.2 \\
    ViT-H+/16 & 840M & 76.6 & 91.7 & 57.7 & 80.3 & 85.7 & 88.0 & -- & -- & & 6.9 & 9.0 \\
    ViT-7B/16 & 6.7B & \textbf{78.5} & \textbf{93.2} & \textbf{59.2} & \textbf{82.1} & \textbf{86.4} & \textbf{89.7} & \textbf{85} (87$^\ast$) & \textbf{95.7} & & 1.2 & 16.0 \\
    \bottomrule
  \end{tabular}
  \caption{Main results: frozen DINOv3 backbones with our views and head, in percent. \Plot, \District{}
  and \FOR{} CV: mean of 3 seeds (SD $\le$ 0.9 \bacc). \FOR{} test: the hidden test set, one head
  (\cref{tab:forspecies}); $^\ast$with the features of two intermediate blocks and three seeds averaged.
  Espoo: backpack MLS, the authors' split (\cref{sec:main}). Throughput and peak GPU memory for
  embedding 32 views per tree on one A100, batches of 16 trees, bfloat16.}
  \label{tab:backbones}
\end{table*}

\Cref{tab:backbones} summarises the method on all datasets. On TreeScanPL, ViT-7B reaches 78.5 \bacc{}
and 93.2 OA on new plots and 59.2 / 82.1 in a new district, and on the FOR-species20K development
set 86.4 / 89.7. Accuracy
increases with backbone size on TreeScanPL, while on \FOR{} the gains beyond ViT-L are within noise; the drop from new plots to a new
district is about 19 \bacc{} points for every backbone, and we return to it in \cref{sec:conclusion}.

\subsection{Comparison with published methods}
\label{sec:main}

\begin{table}[t]
  \centering
  \footnotesize
  \setlength{\tabcolsep}{1.4pt}
  \begin{tabular}{llcc}
    \toprule
    method & trained & OA & F1 \\
    \midrule
    \multicolumn{4}{l}{\emph{published}} \\
    DetailView~\cite{puliti2025forspecies} & CNN, fine-tuned & 79.5 & 78 \\
    ForPT, linear probe~\cite{yue2026forpt} & 3D FM, frozen & 68.7 & -- \\
    ForPT, fine-tuned~\cite{yue2026forpt} & 3D FM$^\ddagger$, fine-tuned & 83.2 & -- \\
    Lee \& Benes~\cite{lee2027threelidars} & 3 CNNs, ${\ge}150$ GPU-h$^\dagger$ & 85.0 & 85$^\ast$ \\
    \midrule
    \multicolumn{4}{l}{\emph{leaderboard only}~\cite{forspecies2026leaderboard}} \\
    PointNet++ / Point-MAE & scratch / SSL & 62 / 65 & 60 / 64 \\
    PTv3 & scratch & 76 & 76 \\
    Point-BERT / PointMamba & 3D SSL & 78 & 77 \\
    YOLOv11, multi-view & CNN & 79 & 78 \\
    DINOv3 H+, log.\ reg. & linear, frozen & 82 & 81 \\
    SPHCNN & -- & 83 & 82 \\
    \midrule
    Ours, ViT-L & head, seconds & 84 & 83 \\
    Ours, ViT-7B & head, 1 min & 85 & 85 \\
    \textbf{Ours}, 7B, + 2 blocks, 3 seeds & 3 heads, 3 min & \textbf{87} & \textbf{87} \\
    \bottomrule
  \end{tabular}
  \caption{FOR-species20K hidden test set (33 species), OA and macro-F1 in percent; Codabench reports
  whole percentages (leaderboard of 14 Oct 2026, best entry per method). Our heads are trained on the
  development set only, and we used 4 of the 5 allowed submissions; our best entry has macro
  precision 88 and macro recall 86.
  $^\dagger$From the authors' repository: about 6\,h per fold at $256^2$ and 24\,h at $512^2$ on one
  RTX 4090, and the submission averages five folds at both sizes with 20 test-time augmentations.
  $^\ddagger$Pretrained on 33 billion points with 64 GH200 GPUs. $^\ast$From the matching
  leaderboard entry. 2 blocks: features of blocks 31 and 39 added; the blocks and the seed averaging
  were chosen by CV on the development set. The test set is rebalanced to at most 100 trees per
  species, which we correct with a prior shift fitted on CV predictions; in a CV simulation of this
  sampling the correction adds about one OA point (supplement). Our embedding of the 20k trees takes 4--5 A100-hours once.}
  \label{tab:forspecies}
\end{table}

\paragraph{FOR-species20K.}
On the hidden test set one ViT-7B head reaches 85 OA and 85 macro-F1, level with the best published
method, and one ViT-L head 84 / 83; with two intermediate blocks and three seeds averaged, ViT-7B
reaches 87 / 87, the highest score on the leaderboard (\cref{tab:forspecies}). The previous best~\cite{lee2027threelidars} fine-tunes three
ConvNeXtV2 networks on multi-channel renders and averages five folds, two render sizes and 20
test-time augmentations; we train three small heads on frozen features, a few minutes in total.

\paragraph{Espoo backpack MLS.}
NormalView~\cite{korkeala2026normalview} fine-tunes a YOLOv11 on normal-vector projections and is
the best method on its own Espoo dataset (7 species, 333 test segments). With the authors' split and
our recipe unchanged, ViT-7B reaches 95.7 OA, 94.5 mean class accuracy and 93.4 macro-F1 (3 seeds, SD
$\le$ 0.5), level with NormalView's 95.5 / 94.8 / 93.1, which averages 50 views at test time; ViT-L
reaches 95.1 / 93.5 / 92.8. Their single split is favourable: ten random splits of the same
composition give 94.2 OA (supplement).

\begin{table}[t]
  \centering
  \footnotesize
  \setlength{\tabcolsep}{3pt}
  \begin{tabular}{lcccc}
    \toprule
    & \multicolumn{2}{c}{held-out plots} & \multicolumn{2}{c}{held-out district} \\
    \cmidrule(lr){2-3} \cmidrule(lr){4-5}
    method & \bacc & OA & \bacc & OA \\
    \midrule
    NormalView~\cite{korkeala2026normalview} & 64.5 & 89.7 & 63.0 & 89.0 \\
    Ours, ViT-L & 78.2 & 92.1 & \textbf{70.2} & \textbf{93.8} \\
    Ours, ViT-7B & \textbf{82.8} & \textbf{94.4} & 70.1 & \textbf{93.8} \\
    \bottomrule
  \end{tabular}
  \caption{NormalView retrained with the authors' code on TreeScanPL, on the same trees: 3,611 training
  trees of five districts, 1,112 trees of held-out plots and the 1,217 trees of a held-out district
  (Herby), 10 genera; their in-distribution validation trees (772), \emph{Tilia} (77) and 16 trees
  outside their split are not used. NormalView: one run, 12 A100-h; ours: 3 seeds. Herby has 1
  \emph{Acer}, 2 \emph{Alnus} and 5 \emph{Fagus} trees, so its \bacc{} is noisy.}
  \label{tab:normalview}
\end{table}

\paragraph{NormalView on TreeScanPL.}
\label{sec:normalview}
Matching NormalView on its own data does not tell whether the two methods are equivalent in general,
so we retrained it with the authors' code and settings on TreeScanPL (\cref{tab:normalview}). On the
same trees it is 18.3 \bacc{} and 4.7 OA points below ViT-7B on held-out plots and 7.1 \bacc{} and 4.8
OA points below in a held-out district, after 12 GPU-hours of fine-tuning against a minute of
head training.

\subsection{Robustness to segmentation errors}
\label{sec:robustness}

In practice the classifier sees trees cut out by a segmentation model, not by hand. We show that
it loses little on trees that a segmenter detects, that training on predicted segments removes most
of that loss, and that the remaining loss comes from trees the segmenter misses or badly truncates. We ran three
segmenters on all 272 plots, the rule-based Arbor~\cite{arbor} and the learned
SegmentAnyTree~\cite{wielgosz2024segmentanytree} and TreeLearn~\cite{henrich2024treelearn}, and matched their instances to the ground-truth (GT)
trees by Hungarian matching on IoU (10\,cm voxels). Median IoU is 0.75, 0.80 and 0.69. The head is
trained on GT segments of the training plots, as before (\Plot{} protocol), and every test tree is
classified twice: from its GT segment and from its matched predicted segment, with size scalars from
each segment. We distinguish all matched trees from detected trees (IoU $\ge 0.5$).
For the latter, we also report accuracy over all GT trees, counting undetected trees as wrong.
This GT-anchored measure excludes unmatched predicted instances and therefore does not penalise
false-positive detections.
We test our classifier only: the question is whether a frozen classifier trained on clean segments
can be used behind a segmentation model, not which classifier is the most robust.

\begin{table}[t]
  \centering
  \footnotesize
  \setlength{\tabcolsep}{1.5pt}
  \begin{tabular}{llcccc}
    \toprule
    & & \multicolumn{2}{c}{all matched, \bacc{} / OA} & detected, OA & end-to-end \\
    \cmidrule(lr){3-4} \cmidrule(lr){5-5} \cmidrule(lr){6-6}
    backbone & segmenter & GT & predicted & GT$\to$pred. & OA \\
    \midrule
    \multirow{3}{*}{ViT-L} & Arbor & 75.1 / 90.8 & 72.7 / 87.7 & 92.0 $\to$ 91.4 & 76.1 \\
    & SAT & 76.2 / 91.8 & 68.5 / 86.7 & 93.7 $\to$ 91.7 & 73.9 \\
    & TreeLearn & 75.5 / 91.3 & 66.2 / 85.2 & 93.9 $\to$ 90.9 & 70.3 \\
    \midrule
    \multirow{3}{*}{ViT-7B} & Arbor & 78.6 / 93.2 & 75.1 / 90.5 & 94.2 $\to$ 93.5 & 77.9 \\
    & SAT & 79.3 / 93.9 & 71.6 / 89.7 & 95.4 $\to$ 93.8 & 75.5 \\
    & TreeLearn & 78.5 / 93.5 & 70.0 / 87.7 & 95.6 $\to$ 92.5 & 71.5 \\
    \bottomrule
  \end{tabular}
  \caption{\Plot{} protocol, GT vs predicted segments of the same trees (3 seeds). All matched: every
  GT tree with a matched instance; this set differs per segmenter, hence the different GT columns. Detected: IoU $\ge 0.5$ (83\%, 81\% and 77\% of the trees).
  End-to-end: detected and correctly classified GT trees / all GT trees. SAT: SegmentAnyTree.}
  \label{tab:segmenters}
\end{table}

\begin{figure}[t]
  \centering
  \includegraphics[width=\linewidth]{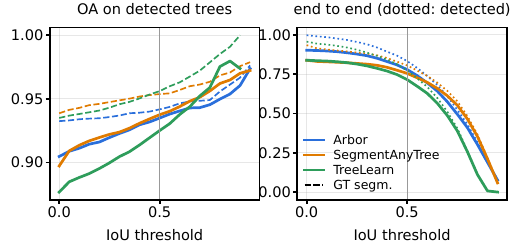}
  \caption{ViT-7B, accuracy against the IoU threshold for a detected tree. Left (y-axis 90--100\%): OA on
  detected trees from predicted (solid) and GT segments (dashed) of the same trees. Right (0--100\%):
  end-to-end OA (solid) and share of trees detected (dotted).}
  \label{fig:iou}
\end{figure}

\paragraph{Accuracy on predicted segments.}
Predicted segments cost 2.7--6.1 OA points over all matched trees (\cref{tab:segmenters}), and the loss
grows as the detection rate falls, from Arbor to TreeLearn. It is concentrated in badly segmented trees:
on detected trees (IoU $\ge 0.5$) OA falls by only 0.6--3.1 points, and the gap closes as the
threshold rises (\cref{fig:iou}). Severe truncation hurts most: SegmentAnyTree segments that hold
less than half of their tree drop from 79 to 37 OA (ViT-L). ViT-7B loses as much as ViT-L but
keeps its lead, and on Arbor segments it matches ViT-L on GT segments. Conifer/broadleaf stays at
97--98\% on predicted segments. End to end, missed detections cost far more than misclassification: at IoU $\ge 0.5$ a
sixth to a quarter of the trees are lost before classification.

\begin{table}[t]
  \centering
  \footnotesize
  \setlength{\tabcolsep}{2.5pt}
  \begin{tabular}{cccllll}
    \toprule
    \multicolumn{3}{c}{training data (ViT-L)} & \multicolumn{4}{c}{test segments, \bacc{} / OA} \\
    \cmidrule(lr){1-3} \cmidrule(lr){4-7}
    pred. & degr. & VD & GT & Arbor & SAT & TreeLearn \\
    \midrule
    & & & 75.0 / 90.8 & 72.7 / 87.7 & 68.5 / 86.7 & 66.2 / 85.2 \\
    & \cmark & \cmark & 75.0 / 91.2 & 72.5 / 88.1 & 71.6 / 88.9 & 67.4 / 86.9 \\
    \cmark & & & 73.8 / 91.5 & 71.5 / 89.5 & 71.2 / 89.9 & 71.9 / 89.9 \\
    \cmark & \cmark & \cmark & \textbf{75.4 / 91.7} & \textbf{74.0 / 89.6} & \textbf{72.7 / 89.9} & \textbf{72.6 / 89.8} \\
    \midrule
    \multicolumn{7}{l}{\emph{test segmenter left out of the training data}} \\
    \cmark & & & -- & 71.6 / 88.6 & 70.9 / 89.1 & 69.0 / 87.4 \\
    \cmark & \cmark & \cmark & -- & 74.3 / 88.8 & 71.7 / 89.1 & 68.2 / 88.0 \\
    \bottomrule
  \end{tabular}
  \caption{Training to reduce the loss, \Plot{} protocol, all matched trees (3 seeds). The head always
  trains on the GT segments of the training plots; pred.\ adds their predicted segments from all three
  segmenters, labelled by the matched GT tree, with precision $\ge 0.5$; degr.\ adds degraded copies,
  synthetic segmentation errors on GT trees (2--8 per tree, more for rare genera), with class weights
  from the GT trees; VD is view dropout, half of the views per sample. All combinations in the
  supplement. SAT: SegmentAnyTree.}
  \label{tab:mitigation}
\end{table}

\paragraph{Training on predicted segments.}
Adding the predicted segments of the training plots to the training set, each labelled with its
matched GT tree, raises OA on predicted segments by 1.8--4.7 points (\cref{tab:mitigation}); on
detected trees, accuracy from predicted segments then matches that from GT segments (e.g.\ TreeLearn
94.6 vs 94.3, supplement), while a gap remains over all matched trees. Alone, it costs 1.2 \bacc{} on GT segments; reweighting or resampling the classes
does not recover it, but view dropout (each training sample sees a random half of its views) does.
Synthetic degradation of GT trees (crown cut by a vertical, oblique or horizontal plane, part of a
neighbouring tree merged in, ground and understorey points added, thinning) gives part of the gain
without any segmenter output. All three together
are best on every test set: balanced accuracy on GT segments rises slightly (75.0 to 75.4), and on
predicted segments by 1.3--6.4 points. For a segmenter not used in training the gain shrinks but
remains (OA +1.1 to +2.8). Render-level augmentation without segmentation errors (rotation, tilt,
scale, thinning) did not help, and view dropout alone changes nothing.

\subsection{Reliability of predictions}
\label{sec:reliability}

An automated inventory needs to know which predictions to trust. We measure how well a score
separates wrong from correct predictions by its AUROC, for ViT-7B under the \Plot{} protocol, on GT
segments and on the segments of the three segmenters. The softmax confidence of the final head is a
weak score (0.85--0.87), because the head is trained with label smoothing. A head trained without
label smoothing is 0.6--2.4 \bacc{} points less accurate, but its confidence is a strong score
(0.92--0.93), also for the errors of the final head (0.91--0.93), so a second head can supply the
confidence at the cost of one more minute of training. Without retraining, the final head can be
scored by the disagreement between its predictions from random halves of the 32 views (0.89--0.90),
which is on a par with Monte Carlo dropout (0.90--0.91) and with an ensemble of three seeds
(0.89--0.90). With any of these stronger scores, the more trusted half of the trees is at least
99.6\% correct on GT and predicted segments alike, against 97.5--98.6\% for the softmax of the final
head. The stronger scores also follow segment quality more closely (Spearman correlation with IoU
0.35--0.55 in magnitude, against 0.16--0.22).

\subsection{Ablation study}
\label{sec:ablation}

\begin{table*}[t]
  \centering
  \footnotesize
  \setlength{\tabcolsep}{4pt}
  \begin{tabular}{llcccccccc}
    \toprule
    & & \multicolumn{3}{c}{ViT-L} & \multicolumn{3}{c}{ViT-7B} & embedding \\
    \cmidrule(lr){3-5} \cmidrule(lr){6-8}
    & variant & \Plot & \District & \FOR & \Plot & \District & \FOR & cost \\
    \midrule
    & \textbf{reference}: 32 views, $448{\times}224$, density, dropout 0.3 & 74.2 & 55.7 & 85.1 & 78.2 & 59.1 & 86.1 & $1\times$ \\
    \midrule
    \multirow{4}{*}{\rotatebox{90}{views}}
    & side + 45° ring only (16 views) & \noise{$-0.5$} & \noise{$-0.3$} & \noise{$-0.6$} & \noise{$-0.3$} & \noise{$\phantom{+}0.0$} & \noise{$-0.2$} & $0.5\times$ \\
    & 20° ring only (8 views) & $-1.4$ & \noise{$-0.9$} & $-1.0$ & $-1.0$ & \noise{$\phantom{+}0.0$} & \noise{$-0.6$} & $0.25\times$ \\
    & all 60 distinct views of the bank & $-1.1$ & $-2.2$ & \noise{$-0.9$} & $-1.2$ & $-3.1$ & \noise{$-0.5$} & $1.9\times$ \\
    & side + top + 6 close-ups of crown and stem (15 views) & $-3.0$ & $-3.6$ & $-1.8$ & $-3.5$ & $-4.5$ & $-1.2$ & $0.5\times$ \\
    \midrule
    \multirow{3}{*}{\rotatebox{90}{resol.}}
    & $224{\times}112$ & $-3.2$ & $-3.1$ & \noise{$-0.9$} & $-3.1$ & $-2.6$ & $-1.0$ & $0.3\times$ \\
    & $672{\times}336$ & \noise{$+0.3$} & \noise{$-0.6$} & \noise{$+0.3$} & $-1.6$ & $-2.2$ & -- & $2\times$ \\
    & $1344{\times}672$ & $+1.0$ & \noise{$-0.4$} & \noise{$+0.2$} & -- & -- & -- & $10\times$ \\
    \midrule
    \multirow{4}{*}{\rotatebox{90}{encoding}}
    & height colour & $+1.1$ & \noise{$+0.8$} & \noise{$\phantom{+}0.0$} & \noise{$-0.4$} & \noise{$+0.2$} & \noise{$+0.3$} & $1\times$ \\
    & intensity colour & $+1.9$ & \noise{$+0.4$} & n/a & \noise{$-0.3$} & \noise{$-0.7$} & n/a & $1\times$ \\
    & nearest-point depth & $-8.6$ & $-8.4$ & $-2.3$ & $-10.6$ & $-10.8$ & -- & $1\times$ \\
    & eye-dome lighting & $-7.7$ & $-8.5$ & $-2.0$ & $-5.6^\S$ & $-7.6^\S$ & -- & $1\times$ \\
    \midrule
    \multirow{4}{*}{\rotatebox{90}{head}}
    & logistic regression on all view features$^\ddagger$ & $-8.8$ & $-8.2$ & $-7.0$ & $-6.0$ & $-5.6$ & $-4.7$ & -- \\
    & no head: 32 views tiled into one image & $-5.1$ & $-4.2$ & $-1.8$ & -- & -- & -- & $0.25\times$ \\
    & gated attention pooling & $-1.4$ & \noise{$-0.9$} & \noise{$-0.7$} & $-2.9$ & $-1.1$ & $-1.6$ & -- \\
    & transformer over views & $-1.2$ & \noise{$-0.5$} & $-1.2$ & $-1.5$ & \noise{$-0.9$} & \noise{$-0.9$} & -- \\
    \bottomrule
  \end{tabular}
  \caption{Design choices: change in \bacc{} from the reference, 3 seeds, each backbone against its
  own reference. Grey: within one point, our seed noise. The 68-view bank holds 8 side views that
  mirror others, hence 60 distinct views. The final head (dropout 0.5) is within one point of the
  reference on every evaluation. $^\ddagger$Against the final head (ViT-L 75.1 / 56.2 / 85.9, ViT-7B 78.5 / 59.2 / 86.4).
  $^\S$At $672{\times}336$, the best size of ViT-7B for this encoding. n/a: FOR-species20K has no
  intensity. --: not run.}
  \label{tab:ablation}
\end{table*}

All layouts, resolutions and encodings in \cref{tab:ablation} are cut from one bank of rendered
views (\cref{sec:method}), so only the head is retrained; the reference is a head with dropout 0.3.

\paragraph{View layout.}
Which views are used matters more than how many: all 60 distinct views of the bank lose to the
32-view subset, 16 side and 45° views are within noise of it, and a layout with close-ups of crown
parts and the stem base is up to 4.5 points below. The azimuth spacing is on a plateau: doubling it to 64 views
changes nothing and halving it costs at most 1.6 points (supplement).

\paragraph{Resolution.}
Reducing the views to $224{\times}112$ costs about 3 points on TreeScanPL, but above
$336{\times}168$ accuracy is flat: full resolution gains one point on \Plot{} with ViT-L, nothing
elsewhere, at $10\times$ the cost, and ViT-7B loses 1--2 points at $672{\times}336$. Point density
matters more: rendering the views from 8,192 or 2,048 points per tree instead of the full cloud costs
ViT-L 5 and 15 points on \Plot, and on \FOR{} OA rises from 62\% for trees with fewer than 2,000
points to 97\% above 50,000.

\paragraph{Pixel encoding.}
Renderings that show only the nearest surface, nearest-point depth and eye-dome
lighting~\cite{boucheny2009edl}, are 8--9 \bacc{} points worse than density with ViT-L and 6--11 with
ViT-7B on TreeScanPL (2.0--2.3 on \FOR), and stacked with density they do not beat density
alone (supplement). This suggests that the interior of the crown, which density shows and surface
renderings hide, carries the information; on solid objects the ranking reverses
(\cref{sec:objects}). Colouring the pixels by mean height or laser intensity helps ViT-L by 1--2
points on \Plot{} and is within noise for ViT-7B; the same holds for full resolution and for
intermediate blocks (supplement), which suggests that the large frozen features already carry what
the extra channel adds.

\paragraph{Head.}
Mean + max pooling with a view-type embedding performs best among the heads we tested: gated attention
pooling~\cite{ilse2018attention} and a transformer over the views are up to 3 points worse for both
backbones, logistic regression on the concatenated features is 5--9
points worse, and tiling the views into one image, so that the backbone itself attends across views,
is 2--5 points worse. The two size scalars add little: height and crown diameter alone reach 16--17
\bacc{} on new plots (chance 9.1; the majority class gives 52.6 OA), and removing them from the head
changes \bacc{} by less than half a point for both backbones (\Plot{} and \District).

\paragraph{Further additions.}
Unfreezing the top four blocks of ViT-L raises OA by one point and lowers
\bacc{} at 45 minutes per fold instead of seconds. Other additions, such as structure-model
features, neighbouring trees, the other dataset as training data or render augmentation, add nothing
(supplement). Two help in CV on \FOR{} only, each by about one OA point: the features of two
intermediate blocks and averaging three seeds; together they make the 87 of \cref{tab:forspecies}.

\paragraph{Error analysis.}
Errors concentrate on \emph{Abies}/\emph{Picea} and \emph{Carpinus}/\emph{Fagus}, on the three
rarest broadleaf genera, and on small trees: trees under 15\,m are 24\% of the trees and 57\% of the
errors. Most of the drop on \District{} comes from one district holding all \emph{Abies} and most
\emph{Fagus}; without it the \District{} \bacc{} is 73.1.

\paragraph{Conifer versus broadleaf.}
Most genus errors stay within the conifers or within the broadleaves. Grouping the genus
predictions of ViT-7B into conifer and broadleaf gives 99.1\% correct trees on new plots, 99.0\% in a
new district and 98.6\% on \FOR, and 97--98\% on the segments of all three segmenters
(\cref{sec:robustness}). For a tree that has been segmented, this distinction is therefore essentially
solved; what remains is detecting the trees.

\subsection{Computational cost}
\label{sec:cost}

Since only the head is trained, the cost is dominated by embedding each tree once
(\cref{tab:backbones}). The smaller backbones are much cheaper and almost as accurate: ViT-H+ embeds
about six times faster than ViT-7B and is 1.9 \bacc{} points below it on \Plot{} and 0.7 on \FOR, and
ViT-L is twelve times faster and 3.4 and 0.5 points below. Both also fit
restricted hardware. We tested this on a laptop with an entry-level GPU (HP ZBook X G1i: NVIDIA RTX
PRO 500 with 6\,GB, of which 5.5\,GB usable, Intel Core Ultra 5 235H, 32\,GB RAM). With batches of 4
trees, ViT-L embeds 1.8 trees/s with 1.5\,GB peak memory, so TreeScanPL is embedded in about an hour,
and ViT-H+ embeds 0.8 trees/s with 3.4\,GB. The head trains there in about a minute per fold with
1.7\,GB, so a 5-fold CV of TreeScanPL takes six minutes once the features exist. For comparison,
retraining NormalView took 12 A100-hours on 3,611 trees (\cref{sec:normalview}).

\section{Transfer between objects and trees}
\label{sec:objects}

\begin{table}[t]
  \centering
  \footnotesize
  \setlength{\tabcolsep}{2pt}
  \begin{tabular}{lccccc}
    \toprule
    & \multicolumn{3}{c}{ScanObjectNN} & & trees \\
    \cmidrule(lr){2-4} \cmidrule(lr){6-6}
    method & BG & ONLY & PB & MN40 & \Plot \\
    \midrule
    \multicolumn{6}{l}{\emph{backbone trained}} \\
    Point-MAE~\cite{pang2022pointmae} & 90.0 & 88.3 & 85.2 & 93.8 & -- \\
    PointNeXt~\cite{qian2022pointnext}, scratch & -- & -- & 87.7 & 94.0 & -- \\
    P2P~\cite{wang2022p2p}, HorNet-L$^\dagger$ & -- & -- & 89.3 & 94.0 & -- \\
    ReCon~\cite{qi2023recon} & \textbf{95.2} & \textbf{93.6} & \textbf{90.6} & \textbf{94.1} & 56.2$^\ast$ \\
    \midrule
    \multicolumn{6}{l}{\emph{backbone frozen}} \\
    Point-MAE~\cite{pang2022pointmae}, MLP-3 & 85.8 & 85.5 & 80.4 & 91.3 & -- \\
    ACT~\cite{dong2023act}, MLP-3 & 87.1 & 87.9 & 81.5 & 92.7 & -- \\
    ReCon~\cite{qi2023recon}, MLP-3 & 90.6 & 90.7 & 83.8 & \textbf{93.0} & -- \\
    P2P~\cite{wang2022p2p}, ViT-B$^\dagger$ & -- & -- & 83.4 & -- & -- \\
    Ours, ViT-L, density & 86.7 & 88.8 & 83.0 & 91.1 & 74.2 \\
    Ours, ViT-L, depth & 88.0 & 89.7 & 83.9 & 91.4 & 65.6 \\
    Ours, ViT-7B, density & 90.3 & 90.6 & 85.3 & 91.9 & \textbf{78.2} \\
    Ours, ViT-7B, depth & \textbf{91.3} & \textbf{91.0} & \textbf{85.7} & 92.3 & 67.6 \\
    \bottomrule
  \end{tabular}
  \caption{The same methods on objects and on trees. Test OA (\%) on the three ScanObjectNN variants
  (BG: OBJ\_BG, ONLY: OBJ\_ONLY, PB: PB\_T50\_RS) and on ModelNet40 (MN40). Ours: rendered from the same 2,048 (ScanObjectNN) or 1,024 (MN40) points
  per object that ReCon receives, mean of 3 seeds (SD $\le$ 0.5), last epoch, no voting, encoding chosen by CV on the training set
  (OBJ\_BG for ScanObjectNN); other rows as reported in~\cite{qi2023recon} and~\cite{wang2022p2p},
  without voting where both are given. Trees: TreeScanPL \Plot, \bacc,
  our reference head (dropout 0.3). $^\ast$Fully fine-tuned with its ScanObjectNN recipe, 1 seed.
  $^\dagger$Normalisation layers tuned, 40-view test-time voting.}
  \label{tab:objects}
\end{table}

Our recipe was developed on trees. We ask whether it also works on ordinary objects, and whether a
method that excels on objects also works on trees. We use the two standard 3D classification
benchmarks: ScanObjectNN~\cite{uy2019scanobjectnn}, real indoor scans of 15 object classes, and
ModelNet40~\cite{wu2015modelnet}, synthetic CAD models of 40 classes. As a representative of 3D
networks we take ReCon~\cite{qi2023recon}, a point transformer pretrained on ShapeNet, the strongest
self-supervised 3D network on ScanObjectNN. We keep the tree pipeline unchanged except for square
views and the pixel encoding, which we choose on the training data; we report the last epoch and
no test-time voting.

\paragraph{Objects.}
On the real scans of ScanObjectNN, ViT-7B is the best method with a frozen backbone on all three
variants of the benchmark (\cref{tab:objects}), ahead of ReCon's frozen features. On the synthetic
ModelNet40 it is within one point of the best frozen 3D features (92.3 against 93.0), plausibly
because those networks were pretrained on ShapeNet, CAD models of the same kind, whereas DINOv3 was
never trained on 3D data. The best networks that fine-tune their backbone stay ahead on both benchmarks,
by 2--5 points.

\paragraph{Trees.}
In the other direction, we fine-tuned ReCon on TreeScanPL with the recipe it uses on ScanObjectNN.
It fits its training trees almost perfectly but reaches only 56.2 \bacc{} on new plots, 22 points
below the frozen ViT-7B, and correcting for class imbalance gains it one point. A model that leads
on objects thus does not transfer to trees without adaptation, while the render-and-embed recipe is competitive on
objects and clearly better on trees. Much of ReCon's deficit comes from its input: with views rendered
from the same 2,048 points per tree, ViT-L falls from 75.1 to 60.6 \bacc{} (\cref{sec:conclusion}).

\paragraph{Pixel encoding.}
The best encoding depends on the object. On ScanObjectNN, nearest-point depth beats density by
up to 1.3 points; on trees it is 8--11 points worse (\cref{tab:objects}). Indoor objects are opaque, so
their nearest surface defines them; a tree crown is porous, and only density shows its interior.

\section{Discussion and conclusion}
\label{sec:conclusion}

A frozen image foundation model can replace the networks that are trained for tree species
classification: on three datasets, density renderings and a pooling head match or exceed fine-tuned
2D and 3D networks, and the only training is a head that takes about a minute.

\paragraph{Why rendered views work.}
Three ingredients explain the result. The first is pretraining. Even with a plain linear
classifier, frozen DINOv3 features reach 82\% OA on the FOR-species20K test set, whereas a linear
probe of ForPT, a 3D foundation model pretrained on forest scans, reaches 68.7\%
(\cref{tab:forspecies}); image models are pretrained on far more data. The second is the rendering.
A crown is porous, and a density image keeps the branching inside it visible. Renderings that show
only the nearest surface lose 6--11 points with the same model (\cref{tab:ablation}), so multiple
views are not enough by themselves. The third is the sampling of the tree: rendered from
the 2,048 points that ReCon receives, our views lose 15 points (\cref{sec:ablation}), which leaves
the frozen ViT-L only 4 points above the fine-tuned ReCon. The advantage is also specific to this kind of object: on solid objects depth is the
better encoding, and fine-tuned 3D networks stay 2--5 points ahead (\cref{sec:objects}).

\paragraph{Use in practice.}
An inventory classifies trees that were cut out by a segmentation model, and there the classifier
holds up: on detected trees it loses at most 3.1 OA points, and training on predicted segments
removes most of that loss. The larger cost lies upstream, because a sixth to a quarter of the trees
are missed or badly truncated before they reach the classifier. For the trees that do reach it, the
confidence of a head trained without label smoothing indicates which predictions to trust, so the
confident majority can be accepted and the rest inspected. Where compute is limited, the smaller
backbones remain close: ViT-H+ and ViT-L stay within 1.9 and 3.4 points of ViT-7B.

\paragraph{Generalisation and limitations.}
A trained head is specific to its data. Balanced accuracy falls from 78.5 on new plots to 59.2 in a
new district, largely because one district holds all \emph{Abies} and most \emph{Fagus} (73.1
without it). Between datasets the gap is wider: on the ten genera they share, a head trained on
FOR-species20K reaches 53.0 \bacc{} on TreeScanPL, against 79.5 for a head trained there, and the
reverse direction gives 52.2 against 89.9; adding either dataset to the training data of the other
does not help (supplement). Benchmark numbers should be read accordingly, since accuracy on FOR-species20K partly
reflects the source dataset of each tree~\cite{lee2027threelidars}. In return, adapting the method is
cheap: the backbone is frozen and every tree is embedded once, so a head for a new region or dataset
trains in about a minute, and the cost of adapting lies in the labelled trees, not in the compute.
We did not measure how many labelled trees a new region requires. Accuracy also depends on dense
scans, so we expect it to be lower on sparse airborne data, which we did not test. Finally, TreeScanPL is
labelled by genus, and some of its trees are captured too poorly to be identified from the scan, so
its attainable accuracy is below 100\%.

\paragraph{Acknowledgements.}
This work was supported by the National Science Centre, Poland, under the Preludium programme
(grant no.\ 2025/57/N/ST10/02820). We gratefully acknowledge the Polish high-performance computing
infrastructure PLGrid (HPC Center: ACK Cyfronet AGH) for providing computer facilities and support within
computational grant no.\ PLG/2026/019251. We thank Lucas Hirsch for his frozen DINOv3 and logistic
regression entry on the FOR-species20K leaderboard.

{
    \small
    \setlength{\bibsep}{0pt plus 0.5pt} %
    \bibliographystyle{ieeenat_fullname}
    \bibliography{main,v2extra}
}

\clearpage
\appendix
\setcounter{table}{0}
\setcounter{figure}{0}
\renewcommand{\thetable}{S\arabic{table}}
\renewcommand{\thefigure}{S\arabic{figure}}
\twocolumn[{\centering\Large\bf Supplementary Material\\[1.5em]}]

This supplement follows the order of the main paper. Unless stated otherwise, numbers are \bacc{} / OA
in percent, means of three seeds, with the protocols of the main paper.

\section{Implementation details}
\label{supp:impl}

\paragraph{Rendering.}
Each tree is voxelised to 2\,cm and rendered once into a bank of 68 views that stores the point count
per pixel: 16 side views 22.5° apart and rings of 8 views looking down at 20°, 45° and 70°, at
$1344{\times}672$ (70°: $672{\times}672$), plus close-ups of crown parts and the stem base used only in
the view-layout ablation. In a density rendering, opposite side views are mirror images, so the 32-view
layout uses the 8 side views within 180°. Each view is scaled to fit the tree with a 5\% margin. Lower
resolutions sum the counts over $f{\times}f$ pixel blocks; $f = 3$ gives the final $448{\times}224$. A
pixel's value is $\log(1+c)$, normalised by the view's maximum, and a grey dilation of radius 1.5\,cm
fills single-pixel holes.

\paragraph{Embedding.}
Each view is replicated to three channels and embedded by DINOv3~\cite{simeoni2025dinov3} with patch size 16 in bfloat16; the
feature is the CLS token concatenated with the mean patch token after the final norm. Throughput and
memory are in Tab.~1 of the paper.

\paragraph{Head and training.}
As in Sec.~3 of the paper: a shared linear projection to 256 dimensions after layer norm, GELU, a learned
view-type embedding, mean and max pooling, the log height and log crown diameter of the segment, and
a two-layer MLP; dropout 0.5; AdamW, lr $10^{-4}$, weight decay 0.05, batch 256, 300 epochs with a
cosine schedule, label smoothing 0.1, class weights $\propto 1/\sqrt{\text{frequency}}$, last epoch.
The ablations of Tab.~6 use the same head with dropout 0.3.

\paragraph{Folds.}
\Plot{} uses 5 folds of whole plots, assigned greedily so that every fold holds a similar share of
each species (rare species weighted up) and of each district; the genus shares follow from the species. \District{} holds out one of the six
districts at a time. \FOR{} uses 5 folds of the development set stratified by species $\times$ source
dataset. All TreeScanPL numbers score the 6,805 trees of the 11 genera with at least 30 trees that lie
completely inside their plot.

\section{Main results}
\label{supp:main}

\begin{table*}[t]
  \centering\footnotesize
  \setlength{\tabcolsep}{4pt}
  \begin{tabular}{lccccccccc}
    \toprule
    & \multicolumn{3}{c}{\Plot} & \multicolumn{3}{c}{\District} & \multicolumn{3}{c}{\FOR, CV} \\
    \cmidrule(lr){2-4} \cmidrule(lr){5-7} \cmidrule(lr){8-10}
    backbone & \bacc & OA & F1 & \bacc & OA & F1 & \bacc & OA & F1 \\
    \midrule
    ViT-S/16  & 72.8 & 89.3 & 71.7 & 53.3 & 77.1 & 49.1 & 84.4 & 85.4 & 80.5 \\
    ViT-B/16  & 74.0 & 90.5 & 73.6 & 55.4 & 78.7 & 51.6 & 84.7 & 86.7 & 82.0 \\
    ViT-L/16  & 75.1 & 90.8 & 74.7 & 56.2 & 79.5 & 52.7 & 85.9 & 87.6 & 83.3 \\
    ViT-H+/16 & 76.6 & 91.7 & 77.2 & 57.7 & 80.3 & 55.6 & 85.7 & 88.0 & 84.0 \\
    ViT-7B/16 & 78.5 & 93.2 & 80.2 & 59.2 & 82.1 & 59.4 & 86.4 & 89.7 & 86.1 \\
    \midrule
    seed SD   & 0.2--0.7 & & & 0.4--0.9 & & & 0.0--0.4 & & \\
    fold SD   & 3.8--6.0 & 1.5--2.1 & & 6.1--9.8 & 24.8--25.7 & & & & \\
    \bottomrule
  \end{tabular}
  \caption{Tab.~1 of the paper with macro-F1 and the spread over seeds and folds. Seed SD: of the
  pooled score over the three seeds. Fold SD: over the 5 plot folds or the 6 districts. The OA spread
  over districts comes from Gorlice, which holds all \emph{Abies} and most \emph{Fagus}
  (\cref{tab:supp_districts}; ViT-7B 29.8 OA there, 81--96 elsewhere).}
  \label{tab:supp_main}
\end{table*}

\Cref{tab:supp_main} adds macro-F1 and the spread over seeds and folds to Tab.~1 of the paper. Seed
noise is below one point everywhere, while folds differ by several points, so all comparisons are
paired on the same folds. A second run of the final configuration changes the three-seed means by up
to 0.3 \bacc{}; we therefore do not interpret differences below one point (grey in the tables).

\begin{table}[t]
  \centering\footnotesize
  \setlength{\tabcolsep}{3pt}
  \begin{tabular}{lrcccc}
    \toprule
    & & \multicolumn{2}{c}{\Plot} & \multicolumn{2}{c}{\District} \\
    \cmidrule(lr){3-4} \cmidrule(lr){5-6}
    genus & trees & ViT-L & ViT-7B & ViT-L & ViT-7B \\
    \midrule
    \emph{Pinus}    & 3,582 & 97.5 & 99.3 & 95.7 & 98.6 \\
    \emph{Picea}    &   907 & 88.4 & 90.2 & 85.4 & 83.8 \\
    \emph{Quercus}  &   525 & 84.6 & 89.5 & 77.9 & 83.7 \\
    \emph{Fagus}    &   490 & 87.2 & 92.1 & 33.5 & 38.3 \\
    \emph{Abies}    &   416 & 84.4 & 85.1 &  6.6 & 11.3 \\
    \emph{Betula}   &   415 & 90.5 & 92.7 & 88.7 & 89.4 \\
    \emph{Carpinus} &   125 & 70.7 & 73.1 & 68.8 & 65.6 \\
    \emph{Larix}    &   106 & 76.4 & 77.4 & 67.9 & 67.0 \\
    \emph{Alnus}    &   102 & 56.2 & 68.0 & 42.2 & 50.0 \\
    \emph{Tilia}    &    77 & 44.2 & 51.9 & 41.6 & 51.1 \\
    \emph{Acer}     &    60 & 45.6 & 44.4 &  9.4 & 12.8 \\
    \bottomrule
  \end{tabular}
  \caption{Recall per genus (\%), mean of 3 seeds. In a new district, \emph{Abies} has no training
  trees (\cref{tab:supp_districts}).}
  \label{tab:supp_genus}
\end{table}

\begin{table}[t]
  \centering\footnotesize
  \setlength{\tabcolsep}{2.5pt}
  \begin{tabular}{lrrrrrr}
    \toprule
    genus & Gorlice & Herby & Katrynka & Milicz & Piensk & Suprasl \\
    \midrule
    \emph{Pinus}    &  55 & 782 & 424 & 802 & 1,192 & 327 \\
    \emph{Picea}    &   7 &  58 & 263 &  23 &    82 & 474 \\
    \emph{Quercus}  &  25 & 251 &  17 &  53 &    75 & 104 \\
    \emph{Fagus}    & 424 &   5 &   2 &  46 &    13 &   0 \\
    \emph{Abies}    & 416 &   0 &   0 &   0 &     0 &   0 \\
    \emph{Betula}   &  19 & 106 &  29 &  43 &   195 &  23 \\
    \emph{Carpinus} &  21 &   0 &  12 &  49 &     0 &  43 \\
    \emph{Larix}    &  22 &  41 &   0 &  32 &    11 &   0 \\
    \emph{Alnus}    &  20 &   2 &   9 &  37 &     1 &  33 \\
    \emph{Tilia}    &   8 &  22 &  12 &  15 &     1 &  19 \\
    \emph{Acer}     &  42 &   1 &   9 &   2 &     0 &   6 \\
    \midrule
    all             & 1,059 & 1,268 & 777 & 1,102 & 1,570 & 1,029 \\
    \bottomrule
  \end{tabular}
  \caption{Scored trees per genus and district. In the \District{} protocol each district is tested
  with a head trained on the other five.}
  \label{tab:supp_districts}
\end{table}

\paragraph{Per-genus results.}
\Cref{tab:supp_genus} gives the recall per genus. On new plots the six most common genera reach 84--99\%, \emph{Carpinus}
and \emph{Larix} 71--77\%, and the three rarest genera, with 60--102 trees each, 44--68\%. The largest confusions
of ViT-7B (seed 0) are \emph{Abies}$\leftrightarrow$\emph{Picea} (59 of 416 and 66 of 907 trees),
\emph{Carpinus}$\to$\emph{Fagus} (24 of 125), \emph{Acer}$\leftrightarrow$\emph{Quercus} (15 of 60 and
16 of 525) and \emph{Larix}$\to$\emph{Picea} (16 of 106).

\paragraph{Genera in a new district.}
The genera are unevenly spread over the districts (\cref{tab:supp_districts}): Gorlice holds all 416
\emph{Abies} and 424 of the 490 \emph{Fagus}, so the head tested there is trained without \emph{Abies}
and with only 66 \emph{Fagus}. The small \emph{Abies} recall that remains (6.6\% and 11.3\%) is
therefore not learned. It arises because the class-weighted label smoothing gives the absent class,
which has the largest class weight, some probability on every tree. Masking that class changes the
\District{} score of ViT-7B only from 59.2 / 82.1 to 58.7 / 81.8. Scored on the genera present in
training, that is without the 416 \emph{Abies}, ViT-7B reaches 63.9 / 86.7 in a new district.

\begin{table}[t]
  \centering\footnotesize
  \setlength{\tabcolsep}{4pt}
  \begin{tabular}{lcc}
    \toprule
    model & \Plot & \District \\
    \midrule
    majority class & 9.1 / 52.6 & 9.1 / 52.6 \\
    size only, logistic regression & 17.2 / 28.9 & 14.9 / 27.3 \\
    size only, boosted trees & 16.1 / 34.5 & 12.6 / 31.3 \\
    \midrule
    ViT-L, final head & 75.1 / 90.8 & 56.2 / 79.5 \\
    ViT-L, head without size scalars & 75.5 / 90.9 & 56.3 / 79.5 \\
    ViT-7B, final head & 78.5 / 93.2 & 59.2 / 82.1 \\
    ViT-7B, head without size scalars & 78.7 / 93.1 & 59.6 / 82.3 \\
    \bottomrule
  \end{tabular}
  \caption{Baselines and the contribution of the two size scalars. Size only: the log height and log
  crown diameter of the segment, with balanced class weights, which lowers their OA below that of the
  majority class.}
  \label{tab:supp_baselines}
\end{table}

\paragraph{Baselines and size scalars.}
\Cref{tab:supp_baselines}: tree size alone identifies the genus poorly, and removing the two size
scalars from the head does not lower \bacc{} ($+0.1$ to $+0.5$): the accuracy comes from the views.

\section{FOR-species20K and Espoo}
\label{supp:for}

\begin{table}[t]
  \centering\footnotesize
  \setlength{\tabcolsep}{3pt}
  \begin{tabular}{llcccc}
    \toprule
    date & model & OA & P & R & F1 \\
    \midrule
    24 Sep & ViT-S/16, earlier 15-view layout, 5 seeds & 83 & -- & -- & -- \\
    7 Oct  & ViT-7B, one head & 85 & 86 & 85 & 85 \\
    14 Oct & ViT-7B, blocks 31 + 39, 3 seeds & 87 & 88 & 86 & 87 \\
    16 Nov & ViT-L, one head & 84 & 83 & 84 & 83 \\
    \bottomrule
  \end{tabular}
  \caption{All our submissions to the FOR-species20K leaderboard: OA and macro precision, recall and
  F1 as reported by Codabench (whole percentages). All heads are trained on the development set only,
  with the prior correction at $\tau = 0.25$. --: not recorded.}
  \label{tab:supp_submissions}
\end{table}

\paragraph{Submissions.}
\Cref{tab:supp_submissions} lists all four of our submissions. The first used an earlier
configuration; the other three are the rows of Tab.~2 of the paper. The additions of the third
submission (two intermediate blocks and three seeds) were chosen by CV on the development set
(\cref{tab:supp_blocks}, \cref{tab:supp_negative}), not by test scores.

\begin{table}[t]
  \centering\footnotesize
  \setlength{\tabcolsep}{2.6pt}
  \begin{tabular}{lccccccc}
    \toprule
    $\tau$ & 0 & 0.1 & 0.2 & \textbf{0.25} & 0.4 & 0.5 & 1.0 \\
    \midrule
    one head        & 87.2 & 87.3 & 87.4 & \textbf{87.4} & 87.4 & 87.1 & 70.5 \\
    3 seeds averaged & 88.0 & 88.4 & 88.4 & \textbf{88.4} & 88.1 & 87.8 & 70.8 \\
    \bottomrule
  \end{tabular}
  \caption{Prior correction, ViT-7B: simulated test OA by correction strength $\tau$, mean over 200
  test sets drawn from the CV predictions as the official test set is drawn (at most 100 trees per
  species, stratified by height and platform).}
  \label{tab:supp_tau}
\end{table}

\paragraph{Prior correction.}
The hidden test set is rebalanced to at most 100 trees per species, whereas the development set
follows the natural frequencies. We divide the predicted probabilities by the training prior raised
to $\tau$ and renormalise. $\tau = 0.25$ was chosen on ViT-S by simulating the rebalancing on the
out-of-fold CV predictions and applied unchanged to every submission. \Cref{tab:supp_tau} repeats the
simulation for ViT-7B: $\tau = 0.25$ lies on a plateau from 0.2 to 0.4, the correction adds 0.2--0.4
OA points, and averaging three seeds adds about one more. The simulation overestimates the real test
score (87.4 against 85 for one head).

\begin{table}[t]
  \centering\footnotesize
  \setlength{\tabcolsep}{3pt}
  \begin{tabular}{lcccccc}
    \toprule
    points per tree & ${<}$2k & 2--5k & 5--10k & 10--20k & 20--50k & ${>}$50k \\
    \midrule
    trees & 1,239 & 1,669 & 1,939 & 2,248 & 3,373 & 7,195 \\
    OA    & 62.2 & 77.7 & 85.3 & 90.1 & 93.3 & 96.7 \\
    \bottomrule
  \end{tabular}
  \caption{FOR-species20K CV, ViT-7B: OA by the number of points of a tree (after voxelisation to
  2\,cm).}
  \label{tab:supp_npts}
\end{table}

\paragraph{Accuracy by platform and point count.}
In CV, ViT-7B reaches 93.6 OA on MLS (1,464 trees, median 67k points), 89.0 on TLS (12,441, 37k) and
90.5 on ULS (3,758, 20k). Accuracy rises steadily with the number of points per tree
(\cref{tab:supp_npts}), from 62\% below 2,000 points to 97\% above 50,000. Platform and point count are
confounded with the source dataset, which itself affects accuracy on this benchmark~\cite{lee2027threelidars};
this may explain why ULS is not worse than TLS despite fewer points.

\begin{table}[t]
  \centering\footnotesize
  \setlength{\tabcolsep}{3pt}
  \begin{tabular}{llccc}
    \toprule
    test on & trained on & \bacc & OA & F1 \\
    \midrule
    TreeScanPL (6,703 trees) & FOR-species20K & 53.0 & 78.7 & 52.3 \\
     & TreeScanPL, \Plot{} CV & 79.5 & 93.4 & 81.1 \\
    \midrule
    FOR-species20K (15,625) & TreeScanPL & 52.2 & 64.6 & 45.6 \\
     & FOR-species20K, CV & 89.9 & 93.1 & 89.5 \\
    \bottomrule
  \end{tabular}
  \caption{Direct transfer, ViT-7B, final head, on the 10 genera both datasets share (FOR species mapped
  to their genus): a head trained on all trees of one dataset is applied to the other without any
  training there, against the target's own CV on the same trees and classes.}
  \label{tab:supp_transfer}
\end{table}

\paragraph{Direct transfer.}
\Cref{tab:supp_transfer} quantifies the gap between the datasets discussed in Sec.~6 of the paper. The
transferred heads keep the common, distinctive genera (\emph{Pinus}, \emph{Picea}, \emph{Betula}: 60--95\%
recall in both directions) but lose the rare and similar ones (\emph{Abies} 15\% and \emph{Tilia} 14\% on
TreeScanPL; \emph{Carpinus} 7\% and \emph{Acer} 11\% on FOR-species20K). On FOR-species20K the
TreeScanPL head reaches 76 OA on MLS, 68 on ULS and 62 on TLS. Adding the other dataset to the training
data does not close the gap (\cref{tab:supp_xdata}).

\paragraph{Espoo backpack MLS.}
NormalView~\cite{korkeala2026normalview} publishes one train/test split of its Espoo dataset (7
species, 333 test segments). Over ten random splits of the same composition, our ViT-7B reaches 94.2
OA on average, against 95.7 on the published split, which is therefore a favourable one. Colouring the
views by normal vectors, as NormalView does, instead of density costs our pipeline 0.9 OA on Espoo and
2.7 \bacc{} on \Plot{} (ViT-L).

\section{Ablations}
\label{supp:ablation}

\begin{table*}[t]
  \centering\footnotesize
  \setlength{\tabcolsep}{5pt}
  \begin{tabular}{llcccc}
    \toprule
    backbone & size of a side view & \Plot & \District & \FOR & trees/s \\
    \midrule
    \multirow{5}{*}{ViT-L} & $224{\times}112$ & 71.0 / 90.6 & 52.6 / 79.3 & 84.2 / 87.2 & 57$^\ast$ \\
    & $336{\times}168$ & 74.5 / 91.4 & 54.9 / 79.7 & 85.1 / 87.8 & 27$^\ast$ \\
    & $\mathbf{448{\times}224}$ & 74.2 / 91.1 & 55.7 / 80.0 & 85.1 / 87.9 & 15 \\
    & $672{\times}336$ & 74.5 / 91.3 & 55.1 / 80.4 & 85.4 / 88.0 & 6.9 \\
    & $1344{\times}672$ & 75.2 / 91.3 & 55.3 / 79.7 & 85.3 / 87.7 & 1.4 \\
    \midrule
    \multirow{2}{*}{ViT-H+} & $\mathbf{448{\times}224}$ & 76.1 / 91.8 & 57.7 / 80.4 & 85.1 / 88.1 & 6.9 \\
    & $672{\times}336$ & 75.5 / 91.7 & 56.7 / 80.7 & 85.3 / 88.2 & 3.1 \\
    \midrule
    \multirow{2}{*}{ViT-7B} & $\mathbf{448{\times}224}$ & 78.2 / 93.0 & 59.1 / 82.0 & 86.1 / 89.7 & 1.2 \\
    & $672{\times}336$ & 76.6 / 92.7 & 56.9 / 81.9 & -- & 0.6 \\
    \bottomrule
  \end{tabular}
  \caption{Resolution of the views, with the ablation head (dropout 0.3) of Tab.~6. All sizes are cut
  from the same bank; the 70° views are square at half the height. Throughput on one A100 for 32 views
  per tree; $^\ast$limited by loading the bank, not by the GPU.}
  \label{tab:supp_resolution}
\end{table*}

\paragraph{Resolution.}
\Cref{tab:supp_resolution}: below $336{\times}168$ \bacc{} drops by about 3 points while OA barely
changes, so the rare genera suffer most. From $336{\times}168$ to $672{\times}336$, ViT-L changes by
less than one point, which makes $336{\times}168$ a cheaper option. Full resolution gains ViT-L one
point on \Plot{} only. ViT-7B loses 1.6--2.2 points at $672{\times}336$, possibly because these images
are further from the resolution at which DINOv3 was pretrained.

\begin{table}[t]
  \centering\footnotesize
  \setlength{\tabcolsep}{2.2pt}
  \begin{tabular}{ccrcccccc}
    \toprule
    \multicolumn{2}{c}{step} & & \multicolumn{3}{c}{ViT-L} & \multicolumn{3}{c}{ViT-7B} \\
    \cmidrule(lr){1-2} \cmidrule(lr){4-6} \cmidrule(lr){7-9}
    side & rings & views & \Plot & \District & \FOR & \Plot & \District & \FOR \\
    \midrule
    45° & 90° & 16 & 73.2 & 54.6 & 85.0 & 76.3 & 58.6 & 85.7 \\
    22.5° & 90° & 20 & 73.3 & 55.5 & 85.6 & 76.9 & 58.7 & 86.0 \\
    45° & 45° & 28 & 74.9 & 55.5 & 85.5 & 77.9 & 59.5 & 86.4 \\
    \textbf{22.5°} & \textbf{45°} & \textbf{32} & 75.1 & 56.2 & 85.9 & 78.5 & 59.2 & 86.4 \\
    11.25° & 45° & 40 & 74.8 & 56.3 & 86.1 & 78.6 & 59.4 & 86.7 \\
    22.5° & 22.5° & 56 & 74.7 & 56.5 & 86.0 & 78.2 & 58.9 & 86.5 \\
    11.25° & 22.5° & 64 & 75.3 & 56.3 & 86.0 & 78.1 & 59.7 & 86.8 \\
    \bottomrule
  \end{tabular}
  \caption{Azimuth step of the side views (over 180°) and of the three oblique rings (over 360°), with
  the total number of views, final head, \bacc{}. OA changes by at most 0.6 points from the 32-view
  layout.}
  \label{tab:supp_spacing}
\end{table}

\paragraph{Azimuth spacing.}
The 32-view layout has 8 side views 22.5° apart, covering 180°, and three rings of 8 views 45° apart,
covering 360°. \Cref{tab:supp_spacing} halves and doubles each step. A finer step, with twice as many side or ring views, changes \bacc{} by $-0.4$ to $+0.5$
at up to twice the embedding cost. A coarser step costs mainly through the rings: on \Plot{}, rings of
4 views cost 1.8 (ViT-L) and 1.6 (ViT-7B) points, 4 side views 0.2 and 0.6, and both together
(16 views) 1.9 and 2.2.

\begin{table}[t]
  \centering\footnotesize
  \setlength{\tabcolsep}{2.5pt}
  \begin{tabular}{llccc}
    \toprule
    backbone & encoding & \Plot & \District & \FOR \\
    \midrule
    \multirow{4}{*}{ViT-L} & density & 74.2 / 91.1 & 55.7 / 80.0 & 85.1 / 87.9 \\
    & height colour & 75.3 / 91.2 & 56.5 / 80.2 & 85.1 / 88.0 \\
    & intensity colour & 76.1 / 92.0 & 56.1 / 79.6 & n/a \\
    & RGB: dens./height/int. & 75.6 / 91.9 & 55.0 / 80.4 & n/a \\
    \midrule
    \multirow{3}{*}{ViT-H+} & density & 76.1 / 91.8 & 57.7 / 80.4 & 85.1 / 88.1 \\
    & height colour & 76.0 / 91.5 & 57.1 / 80.1 & 85.2 / 88.1 \\
    & intensity colour & 75.9 / 92.3 & 57.2 / 80.2 & n/a \\
    \midrule
    \multirow{3}{*}{ViT-7B} & density & 78.2 / 93.0 & 59.1 / 82.0 & 86.1 / 89.7 \\
    & height colour & 77.8 / 92.8 & 59.3 / 82.4 & 86.4 / 89.6 \\
    & intensity colour & 77.9 / 93.4 & 58.4 / 82.0 & n/a \\
    \bottomrule
  \end{tabular}
  \caption{Coloured encodings, ablation head. Colour encodes the mean height (blue at 0\,m to red at
  ${\ge}30$\,m) or the mean normalised laser intensity of the points in a pixel, brightness the density.
  n/a: FOR-species20K has no intensity.}
  \label{tab:supp_colour}
\end{table}

\paragraph{Pixel encoding.}
\Cref{tab:supp_colour}: height and intensity colour help ViT-L by 1.1 and 1.9 \bacc{} on \Plot{} and are
within 0.7 points of density for ViT-H+ and ViT-7B. Intensity raises OA within known sites but not in a
new district, as it depends on scanner and site. Packing the quantities into separate RGB channels is
worse than colour over density brightness in a new district.

We stacked only eye-dome lighting with density. Adding the 32 EDL views to the 32 density views (one
seed) changes \bacc{} by $+0.5$ (\Plot) and $+1.8$ (\District) for ViT-L, a gain that shrinks to $+0.9$
against the three-seed mean of density, and by $-0.1$ and $+0.3$ for ViT-7B. Depth-attenuated density,
where a point counts $e^{-kd}$ with $d$ its normalised depth, stays within 0.6 points of density for
$k = 1, 2, 4$ (ViT-L, one seed).

\begin{table}[t]
  \centering\footnotesize
  \setlength{\tabcolsep}{2.5pt}
  \begin{tabular}{llccc}
    \toprule
    backbone & blocks & \Plot & \District & \FOR \\
    \midrule
    \multirow{5}{*}{ViT-L} & 23 (last) & 75.1 / 90.8 & 56.2 / 79.5 & 85.9 / 87.6 \\
    & 19 + 23 & 75.5 / 91.3 & 56.8 / 80.0 & 86.2 / 88.5 \\
    & 15 + 19 + 23 & 74.9 / 91.4 & 56.6 / 79.9 & 86.5 / 88.7 \\
    & 11 + 15 + 19 + 23$^\ast$ & 74.3 / 91.5 & 55.5 / 79.9 & 86.8 / 89.0 \\
    & 7 + 11 + 15 + 19 + 23$^\ast$ & 75.6 / 91.3 & 55.5 / 79.3 & 86.1 / 88.8 \\
    \midrule
    \multirow{2}{*}{ViT-7B} & 39 (last) & 78.5 / 93.2 & 59.2 / 82.1 & 86.4 / 89.7 \\
    & 31 + 39 & 79.2 / 93.6 & 59.4 / 82.2 & 86.7 / 90.3 \\
    \bottomrule
  \end{tabular}
  \caption{Features of intermediate blocks concatenated to those of the last block, final head.
  $^\ast$One seed; the last block alone gives 74.9 / 91.0, 55.4 / 79.4 and 85.9 / 87.7 on that seed.}
  \label{tab:supp_blocks}
\end{table}

\paragraph{Intermediate blocks.}
\Cref{tab:supp_blocks}: adding the CLS and mean patch tokens of earlier blocks changes \bacc{} by
less than one point on TreeScanPL for both backbones. On \FOR{} two blocks raise OA by 0.9 (ViT-L) and 0.6
(ViT-7B) points, which is why the third submission uses blocks 31 and 39.

\begin{table}[t]
  \centering\footnotesize
  \setlength{\tabcolsep}{4pt}
  \begin{tabular}{lcc}
    \toprule
    views rendered from & \Plot & \District \\
    \midrule
    all points of the tree & 75.1 / 90.8 & 56.2 / 79.5 \\
    32,768 random points & 73.9 / 90.5 & 55.3 / 79.2 \\
    8,192 random points & 69.8 / 89.0 & 52.5 / 77.9 \\
    2,048 points, farthest-point sampled & 60.6 / 84.6 & 45.2 / 74.1 \\
    \quad + points drawn with radius ${\ge}2$\,px & 59.0 / 83.4 & 44.5 / 73.4 \\
    \midrule
    ReCon, fine-tuned on 2,048 points$^\ast$ & 56.2 / 84.9 & -- \\
    \bottomrule
  \end{tabular}
  \caption{Views rendered from a subsample of each tree's points, ViT-L, final head. Trees with fewer
  points keep all of them; the size scalars come from the subsample. $^\ast$Tab.~7 of the paper, one
  seed.}
  \label{tab:supp_subsample}
\end{table}

\paragraph{Point density.}
\Cref{tab:supp_subsample}: views rendered from fewer points lose accuracy steadily, and with the 2,048
points that ReCon receives the frozen ViT-L is only 4 \bacc{} points above the fine-tuned ReCon.
Drawing the sparse points larger does not help. Together with \cref{tab:supp_npts}, this indicates that
the fine structure resolved by dense scans carries much of the class information.

\section{Segmentation robustness}
\label{supp:robustness}

\begin{table}[t]
  \centering\footnotesize
  \setlength{\tabcolsep}{4pt}
  \begin{tabular}{lccc}
    \toprule
    segmenter & GT trees with a segment & median IoU & IoU ${\ge}$ 0.5 \\
    \midrule
    Arbor & 99.5\% & 0.75 & 81.5\% \\
    SegmentAnyTree & 93.0\% & 0.80 & 79.2\% \\
    TreeLearn & 93.2\% & 0.69 & 71.7\% \\
    \bottomrule
  \end{tabular}
  \caption{Match quality over all 10,417 GT trees of the 272 plots, including those outside the
  scored set; instances matched to GT trees by Hungarian matching on IoU of 10\,cm voxels.}
  \label{tab:supp_match}
\end{table}

\begin{table}[t]
  \centering\footnotesize
  \setlength{\tabcolsep}{2.4pt}
  \begin{tabular}{lrcclrcc}
    \toprule
    IoU & trees & GT & Arbor & recall & trees & GT & Arbor \\
    \midrule
    ${<}$0.25 & 290 & 84 & 50 & ${<}$0.5 & 397 & 88 & 68 \\
    0.25--0.5 & 827 & 85 & 75 & 0.5--0.75 & 635 & 89 & 85 \\
    0.5--0.75 & 2,109 & 90 & 89 & 0.75--0.9 & 1,316 & 89 & 88 \\
    0.75--0.9 & 2,220 & 92 & 91 & ${\ge}$0.9 & 4,438 & 92 & 90 \\
    ${\ge}$0.9 & 1,340 & 96 & 95 & & & & \\
    \bottomrule
  \end{tabular}
  \caption{OA of the same trees from their GT and their Arbor segments, by match quality, ViT-L, one
  seed. Recall: the share of the GT tree's points in the segment.}
  \label{tab:supp_bins}
\end{table}

\paragraph{Segmenters.}
We use the predictions of three automatic segmenters on all 272 plots:
Arbor~\cite{arbor} with its default parameters, and SegmentAnyTree~\cite{wielgosz2024segmentanytree}
and TreeLearn~\cite{henrich2024treelearn} with their released models (for TreeLearn the checkpoint
trained on diverse data, with its default pipeline configuration). None of them was trained or tuned
on TreeScanPL.

\paragraph{Where the loss comes from.}
\Cref{tab:supp_match} gives the match quality of the three segmenters and \cref{tab:supp_bins} the
accuracy by quality bin. Above IoU 0.5 the classifier loses at most one point per bin. The loss is
concentrated below 0.5, among trees that are harder even from their GT segments, mostly small,
suppressed trees in dense stands; ViT-7B behaves the same. Truncation hurts most: trees that
SegmentAnyTree cuts to less than half of their points fall from 79 to 37 OA, against 88 to 68 for
Arbor, and merging with neighbours (precision ${<}$0.5) costs about 20 points for both. SegmentAnyTree
therefore loses more than Arbor despite its higher median IoU.

\begin{table}[t]
  \centering\footnotesize
  \setlength{\tabcolsep}{2pt}
  \begin{tabular}{lcccc}
    \toprule
    added to training & GT & Arbor & SAT & TreeLearn \\
    \midrule
    nothing (GT only) & 75.0 / 90.8 & 72.7 / 87.7 & 68.5 / 86.7 & 66.2 / 85.2 \\
    IoU ${\ge}$ 0.8 & 73.6 / 91.1 & 71.5 / 88.5 & 69.8 / 88.5 & 71.0 / 88.1 \\
    IoU ${\ge}$ 0.5 & 73.9 / 91.6 & 72.1 / 89.4 & 70.6 / 89.7 & 71.7 / 89.5 \\
    precision ${\ge}$ 0.5 & 73.8 / 91.5 & 71.5 / 89.5 & 71.2 / 89.9 & 71.9 / 89.9 \\
    \midrule
    \multicolumn{5}{l}{\emph{OA on detected trees (IoU ${\ge}$ 0.5) from predicted segments}} \\
    nothing (GT only) & & 91.4 & 91.7 & 90.9 \\
    precision ${\ge}$ 0.5 & & 92.7 & 93.7 & 94.6 \\
    same trees, GT segments & & 92.6 & 94.1 & 94.3 \\
    \bottomrule
  \end{tabular}
  \caption{Training on predicted segments, ViT-L, \Plot{} protocol, all matched trees. The predicted
  segments of the training plots from all three segmenters are added, each labelled with its matched
  GT tree and filtered by match quality. SAT: SegmentAnyTree.}
  \label{tab:supp_predtrain}
\end{table}

\paragraph{Training on predicted segments.}
\Cref{tab:supp_predtrain} compares filters for the added segments. IoU ${\ge}$ 0.5 and precision ${\ge}$ 0.5
are similar and better than IoU ${\ge}$ 0.8; near-perfect segments add little. With precision ${\ge}$ 0.5,
OA on detected trees from predicted segments is within 0.4 points of that from their GT segments for all
three segmenters. When the test segmenter is left out of the training data, about half of the gain remains
(OA $+0.9$, $+2.4$ and $+2.2$ for Arbor, SegmentAnyTree and TreeLearn).

\begin{table}[t]
  \centering\footnotesize
  \setlength{\tabcolsep}{2.5pt}
  \begin{tabular}{cccllll}
    \toprule
    \multicolumn{3}{c}{training data} & \multicolumn{4}{c}{test segments} \\
    \cmidrule(lr){1-3} \cmidrule(lr){4-7}
    pred. & degr. & VD & GT & Arbor & SAT & TreeLearn \\
    \midrule
    & & & 75.0 / 90.8 & 72.7 / 87.7 & 68.5 / 86.7 & 66.2 / 85.2 \\
    & & \cmark & 75.0 / 91.1 & 72.2 / 87.5 & 69.4 / 87.2 & 66.1 / 85.0 \\
    & \cmark & & 74.2 / 91.2 & 71.9 / 88.3 & 70.4 / 88.8 & 66.1 / 87.1 \\
    & \cmark & \cmark & 75.0 / 91.2 & 72.5 / 88.1 & 71.6 / 88.9 & 67.4 / 86.9 \\
    \cmark & & & 73.8 / 91.5 & 71.5 / 89.5 & 71.2 / 89.9 & 71.9 / 89.9 \\
    \cmark & & \cmark & 74.8 / 91.7 & 72.7 / 89.4 & 72.1 / 90.2 & 72.8 / 89.8 \\
    \cmark & \cmark & \cmark & \textbf{75.4 / 91.7} & \textbf{74.0 / 89.6} & \textbf{72.7 / 89.9} & \textbf{72.6 / 89.8} \\
    \midrule
    \multicolumn{7}{l}{\emph{test segmenter left out of the training data}} \\
    \cmark & & & -- & 71.6 / 88.6 & 70.9 / 89.1 & 69.0 / 87.4 \\
    \cmark & \cmark & \cmark & -- & 74.3 / 88.8 & 71.7 / 89.1 & 68.2 / 88.0 \\
    \bottomrule
  \end{tabular}
  \caption{All combinations behind Tab.~5 of the paper, ViT-L, \Plot{} protocol, all matched trees.
  pred.: predicted segments, precision ${\ge}$ 0.5; degr.: synthetically degraded copies of the GT
  trees; VD: view dropout, half of the views per training sample. Predicted segments with degraded
  copies but without view dropout were not run.}
  \label{tab:supp_mitigation}
\end{table}

\begin{table}[t]
  \centering\footnotesize
  \setlength{\tabcolsep}{3pt}
  \begin{tabular}{l>{\raggedright\arraybackslash}p{5.3cm}c}
    \toprule
    error & change to a GT tree of $n$ points & $p$ \\
    \midrule
    side cut    & a vertical plane removes U(0.05, 0.35) of the points & 0.35 \\
    oblique cut & a plane with its normal 20--70° above the horizontal removes U(0.05, 0.35) of the points & 0.3 \\
    top cut     & removes the top U(0.05, 0.25) of the height & 0.2 \\
    base cut    & removes the points below U(0.5, 3)\,m, at most 20\% of the height & 0.15 \\
    ground      & adds the plot's non-tree points within U(0.5, 2.5)\,m of the stem base and up to
                  U(0.2, 2)\,m above it, at most U(0.05, 0.5)$\,n$ points; only without a base cut & 0.3 \\
    merge       & adds the U(0.05, 0.4)$\,n$ points of one of the 3 nearest GT trees that lie closest
                  to this tree & 0.4 \\
    \bottomrule
  \end{tabular}
  \caption{Synthetic segmentation errors of the degraded training copies. Each error is drawn
  independently with probability $p$, redrawn until at least one applies. U: uniform.}
  \label{tab:supp_degrade}
\end{table}

\paragraph{Degraded copies.}
Each degraded copy starts from the GT points of a training tree and receives the errors of
\cref{tab:supp_degrade}, followed by changes of acquisition and shape: mirroring with $p = 0.5$, a random azimuth, a tilt of up to 4°, isotropic
scaling by $e^{U(-0.1,\,0.1)}$ and of height against width by $e^{U(-0.07,\,0.07)}$, thinning to a
log-uniform share of 0.25--1 of the points (for half of the copies with a vertical gradient) and
1\,cm Gaussian jitter. Rare genera get more copies, $\lceil 600/n_g \rceil$ per tree clipped to 2--8,
where $n_g$ is the number of trees of the genus: 2 for the six most common genera, 5 for
\emph{Carpinus}, 6 for \emph{Larix} and \emph{Alnus} and 8 for \emph{Tilia} and \emph{Acer}. Every training sample, whether GT
segment, predicted segment or copy, has weight one, and the class weights are computed from the GT
trees alone. The parameters were set once by hand and used unchanged in all runs.

\paragraph{All combinations.}
\Cref{tab:supp_mitigation} is the full set of runs behind Tab.~5 of the paper. View dropout alone changes
nothing; degraded copies alone cost 0.8 \bacc{} on GT segments, and view dropout recovers it; predicted
segments alone cost 1.2 \bacc{} on GT segments, because the added segments come mostly from the common
genera. Neither reweighting nor resampling the classes recovers that loss, but view dropout does.

\section{Reliability of predictions}
\label{supp:reliability}

\begin{table*}[t]
  \centering\footnotesize
  \setlength{\tabcolsep}{3.5pt}
  \begin{tabular}{lccccccccccc}
    \toprule
    & \multicolumn{4}{c}{AUROC, wrong vs.\ correct} & \multicolumn{4}{c}{OA of the more trusted half} & \multicolumn{3}{c}{AUROC, IoU ${<}$ 0.5} \\
    \cmidrule(lr){2-5} \cmidrule(lr){6-9} \cmidrule(lr){10-12}
    score & GT & Arbor & SAT & TreeLearn & GT & Arbor & SAT & TreeLearn & Arbor & SAT & TreeLearn \\
    \midrule
    softmax, final head & 0.874 & 0.845 & 0.868 & 0.859 & 98.6 & 97.6 & 98.0 & 97.5 & 0.65 & 0.70 & 0.69 \\
    disagreement of view subsets & 0.902 & 0.892 & 0.885 & 0.901 & 99.9 & 99.8 & 99.8 & 99.9 & 0.74 & 0.79 & 0.80 \\
    Monte Carlo dropout & 0.910 & 0.903 & 0.907 & 0.908 & 99.9 & 99.8 & 99.9 & 99.8 & 0.74 & 0.81 & 0.79 \\
    ensemble of 3 seeds & 0.898 & 0.885 & 0.901 & 0.888 & 99.9 & 99.7 & 99.7 & 99.6 & 0.76 & 0.82 & 0.80 \\
    softmax, head without label smoothing & \textbf{0.933} & \textbf{0.922} & \textbf{0.922} & \textbf{0.919} & 99.9 & 99.8 & 99.7 & 99.8 & 0.74 & 0.79 & 0.79 \\
    \bottomrule
  \end{tabular}
  \caption{Confidence scores for ViT-7B, \Plot{} protocol, GT segments and the matched segments of the
  three segmenters, mean of 3 seeds. Left: separation of wrong from correct predictions of the head that
  produces the score. Middle: OA of the half of the trees with the highest confidence. Right: separation
  of badly segmented trees from the rest. SAT: SegmentAnyTree.}
  \label{tab:supp_reliability}
\end{table*}

\Cref{tab:supp_reliability} details Sec.~4.4 of the paper. \emph{Softmax} is one minus the maximum
class probability. \emph{Disagreement of view subsets} is the mutual information between the class and
the subset over 20 random subsets of 16 of the 32 views, which the view-type embedding makes valid
inputs. \emph{Monte Carlo dropout} is the mutual information over 20 forward passes with dropout
active, and the \emph{ensemble} that over the three seed heads. The \emph{head without label
smoothing} is trained identically except for the smoothing; it is 0.3--0.9 OA points less accurate than
the final head (92.6 against 93.2 on GT segments). Its confidence also ranks the errors of the final
head well (AUROC 0.925, 0.912, 0.915 and 0.914), so it can be trained as a second head that supplies
only the confidence.

The stronger scores follow segment quality only moderately: they detect trees with IoU below 0.5 at an
AUROC of 0.74--0.82, against 0.65--0.70 for the softmax of the final head. Most badly segmented trees
are still classified correctly (64--73\% by the head without label smoothing), so confidence cannot replace a check of the segmentation.

\begin{table}[t]
  \centering\footnotesize
  \setlength{\tabcolsep}{2.2pt}
  \begin{tabular}{lrccccc}
    \toprule
    genus & trees & softmax & view dis. & MC drop. & seeds & no LS \\
    \midrule
    \emph{Pinus}    & 3,582 & 40 & 84 & 86 & 81 & 74 \\
    \emph{Picea}    &   907 & 71 & 27 & 21 & 29 & 43 \\
    \emph{Quercus}  &   525 & 63 &  4 &  4 &  7 & 21 \\
    \emph{Fagus}    &   490 & 64 &  3 &  5 &  6 & 14 \\
    \emph{Abies}    &   416 & 56 &  2 &  8 & 13 & 11 \\
    \emph{Betula}   &   415 & 70 & 22 & 13 & 23 & 32 \\
    \emph{Carpinus} &   125 & 49 &  1 &  4 &  4 &  2 \\
    \emph{Larix}    &   106 & 55 & 15 &  8 & 22 & 18 \\
    \emph{Alnus}    &   102 & 25 &  0 &  0 &  3 &  0 \\
    \emph{Tilia}    &    77 & 20 &  0 &  1 &  3 &  0 \\
    \emph{Acer}     &    60 & 21 &  1 &  1 &  2 &  0 \\
    \midrule
    \emph{Pinus} among kept & & 41.6 & 88.4 & 90.3 & 85.0 & 77.6 \\
    OA of kept & & 98.6 & 99.9 & 99.9 & 99.9 & 99.9 \\
    \midrule
    \multicolumn{7}{l}{\emph{threshold per predicted genus}} \\
    kept per genus & & 31--52 & 31--52 & 32--52 & 34--51 & 31--54 \\
    OA of kept      & & 98.8 & 98.1 & 98.5 & 98.1 & 98.8 \\
    \bacc{} of kept & & 96.6 & 93.7 & 94.8 & 93.7 & 96.4 \\
    \bottomrule
  \end{tabular}
  \caption{Share of each genus kept in the more trusted half (\%), ViT-7B, \Plot{} protocol, GT
  segments, mean of 3 seeds; scores as in \cref{tab:supp_reliability}. Top: one threshold over all
  trees (\emph{Pinus} are 52.6\% of all trees). Bottom: the more confident half of the trees predicted as
  each genus. OA and \bacc{} are those of the final head (78.5 \bacc{} on all trees); the head without
  label smoothing (no LS) supplies only the confidence.}
  \label{tab:supp_coverage}
\end{table}

\paragraph{Which trees are trusted.}
All four stronger scores reach at least 99.6 OA on the more trusted half, but with one threshold over
all trees this half is mostly \emph{Pinus} (\cref{tab:supp_coverage}). They keep 74--86\% of the
\emph{Pinus} trees but at most 4\% of the four rarest broadleaf genera, whereas the softmax of the
final head keeps 20--71\% of every genus. To accept confident predictions of every genus, a threshold
per predicted genus is the better choice. Keeping the more confident half of each predicted genus
retains 31--54\% of every genus at 98.1--98.8 OA, and the two softmax scores do best; on the segments
of the three segmenters the softmax of the final head reaches 96.6--97.6 OA.

\section{What did not help}
\label{supp:negative}

\begin{table}[t]
  \centering\footnotesize
  \setlength{\tabcolsep}{1.5pt}
  \begin{tabular}{lcccll}
    \toprule
    addition to the final recipe & \Plot & \District & \FOR & model & cost \\
    \midrule
    \multicolumn{6}{l}{\emph{more input}} \\
    QSM features in the head & \noise{$-0.2$} & \noise{$-0.5$} & -- & L & QSM \\
    wood/leaf colour from Arbor & \noise{$-0.3$} & \noise{$+0.3$} & -- & L & segm. \\
    EDL views added (64 views)$^\S$ & \noise{$-0.1$} & \noise{$+0.3$} & -- & 7B & $2\times$ \\
    neighbouring trees, all & \noise{$+0.7$} & $-3.0$ & n/a & 7B & plot \\
    neighbours, 20\% least reliable & $+1.1$ & $-1.7$ & n/a & 7B & plot \\
    other dataset pooled in & $-2.4$ & $+1.0$ & \noise{$-0.3$} & 7B & $2\times$ \\
    head pretrained on the other$^\P$ & \noise{$+0.2$} & $+1.1$ & \noise{$-0.2$} & 7B & $2\times$ \\
    \multicolumn{6}{l}{\emph{more model}} \\
    blocks 19 + 23 added & \noise{$+0.4$} & \noise{$+0.6$} & \noise{$+0.3$}$^{\dagger}$ & L & $2\times$ \\
    blocks 31 + 39 added & \noise{$+0.7$} & \noise{$+0.2$} & \noise{$+0.3$}$^{\dagger}$ & 7B & $2\times$ \\
    top 4 blocks fine-tuned$^\|$ & \noise{$-0.9$}$^{\dagger}$ & -- & -- & L & 45 min \\
    ensemble with ViT-H+ & \noise{$-0.6$} & \noise{$-0.1$} & \noise{$-0.2$} & 7B & $1.2\times$ \\
    \multicolumn{6}{l}{\emph{more training}} \\
    three seeds averaged & \noise{$+0.1$} & \noise{$\phantom{+}0.0$} & $+1.0$$^{\dagger}$ & 7B & $3\times$ \\
    render augmentation & $-2.2$ & $-1.9$ & -- & L & copies \\
    hierarchical labels$^\ast$ & \noise{$-0.2$} & \noise{$+0.2$} & \noise{$-0.6$} & L & -- \\
    \bottomrule
  \end{tabular}
  \caption{Additions to the final recipe: change in \bacc{} (3 seeds unless marked; grey: within one
  point). Cost: in embedding, features or head training. $^\dagger$OA changes more: blocks $+0.9$
  (ViT-L) and $+0.6$ (ViT-7B) OA on \FOR, fine-tuning $+1.1$ OA, seeds $+0.9$ OA on \FOR.
  $^\ast$Earlier 15-view layout. $^\S$One seed. $^\|$One fold, one seed. $^\P$Against a head trained equally long (150 epochs)
  on the target alone. n/a: FOR-species20K trees have no plot context. --: not run.}
  \label{tab:supp_negative}
\end{table}

\Cref{tab:supp_negative} lists the additions to the final recipe that we tried, with the change in
\bacc{} on the three evaluations.

\paragraph{More input.}
\emph{QSM features}: 136 handcrafted descriptors (stem, branching, crown shape) of a quantitative
structure model fitted by Arbor to the wood points of each GT tree, passed through a small encoder
and appended to the pooled vector of the head. On their own they reach 43 \bacc{} (12 species), and
rendering the QSM cylinders as images 46, so the structure they describe is already visible in the
density views.
\emph{Wood/leaf colour}: the views coloured by Arbor's per-point wood probability, brightness from
density.
\emph{EDL views added}: the 32 eye-dome-lighting views embedded alongside the 32 density views, the
head pooling over 64.
\emph{Neighbouring trees}: a learned linear correction of a tree's log-probabilities from the mean
predictions of its 8 nearest trees and of its plot, applied to every tree or only to the 20\% with the
highest view disagreement. It helps uncertain trees, costs confident ones, and hurts in a new
district, where the neighbours are as unfamiliar as the tree.
\emph{Other dataset}: see \cref{tab:supp_xdata}.

\paragraph{More model.}
\emph{Intermediate blocks}: see \cref{tab:supp_blocks}.
\emph{Fine-tuning}: the top four blocks of ViT-L and the final norm trained with the head for 12
epochs on 8 random views per batch (backbone lr $10^{-4}$, decaying $0.8\times$ per block), then the
features re-extracted and a standard head trained; one fold, one seed, about 45 minutes per fold
against seconds for the head alone. Unfreezing one block at lr $2\cdot 10^{-5}$ changes nothing.
\emph{Ensemble}: the equal-weight mean of the seed-averaged probabilities of ViT-7B and ViT-H+.

\paragraph{More training.}
\emph{Seeds}: the probabilities of the three seeds averaged before the argmax; the TreeScanPL numbers of
the paper are means over seeds of single-seed models.
\emph{Render augmentation}: training copies of every tree with only the acquisition changes of the
degraded copies (\cref{supp:robustness}): mirroring, a random azimuth, tilt, rescaling, thinning and
jitter before rendering. It hurts, whereas the degraded copies, which add segmentation errors, raise
OA on predicted segments (\cref{tab:supp_mitigation}).
\emph{Hierarchical labels}: one softmax over species whose loss also scores the genus, family, order
and conifer/broadleaf probabilities obtained by summing; it makes the errors slightly milder and the
accuracy no better at any level.

\begin{table}[t]
  \centering\footnotesize
  \setlength{\tabcolsep}{3pt}
  \begin{tabular}{lccc}
    \toprule
    training & \Plot & \District & \FOR \\
    \midrule
    target only, 300 epochs (final) & 78.5 / 93.2 & 59.2 / 82.1 & 86.4 / 89.7 \\
    joint & 76.1 / 92.3 & 60.2 / 82.9 & 86.1 / 89.5 \\
    joint + dataset token & 77.2 / 92.4 & 59.5 / 82.3 & 86.0 / 89.5 \\
    multitask & 76.2 / 92.8 & 58.9 / 82.4 & 85.7 / 89.8 \\
    pretrain on the other & 80.4 / 92.8 & 62.2 / 82.5 & 86.7 / 89.3 \\
    \midrule
    target only, 100 epochs & 80.1 / 92.8 & 61.5 / 82.2 & 86.8 / 89.0 \\
    target only, 150 epochs & 80.2 / 93.1 & 61.1 / 82.3 & 86.9 / 89.5 \\
    target only, 200 epochs & 79.9 / 93.2 & 60.3 / 82.2 & 86.6 / 89.6 \\
    \bottomrule
  \end{tabular}
  \caption{TreeScanPL and FOR-species20K as extra training data for each other, and the training length
  of the ViT-7B head (3 seeds, seed SD ${\le}$ 1.3 \bacc{}). On a second draw of the plot folds, used for
  no other choice, 150 epochs give 79.4 against 77.8 at 300.}
  \label{tab:supp_xdata}
\end{table}

\paragraph{Training with the other dataset.}
Both datasets are embedded with the same views and frozen ViT-7B; only the head is trained, and every
run is scored on the target's own CV (\cref{tab:supp_xdata}). \emph{Joint}: one pool and one label
space; source trees of a target class take its label, the others become extra classes. \emph{Dataset
token}: joint plus a dataset indicator. \emph{Multitask}: a shared head with one output layer per
dataset. \emph{Pretrain}: the head is trained on the source for 300 epochs, its last layer replaced,
and the whole head fine-tuned on the target for 150 epochs. Pooling hurts on new plots. Pretraining
helps \bacc{} mostly because the fine-tuned head trains for 150 epochs: a head trained from scratch for
150 epochs recovers the gain on new plots and all but 1.1 points in a new district.

\paragraph{Training length.}
The same table shows that the ViT-7B head is slightly overtrained at 300 epochs: 100--200 epochs give
1.4--1.7 more \bacc{} on \Plot{} and 1.1--2.3 in a new district, with OA within 0.4 points. We kept 300
epochs for all backbones, so the ViT-7B numbers of the paper are slightly conservative.

\section{Object benchmarks}
\label{supp:objects}

\paragraph{Protocol.}
We use the official train/test files of the three ScanObjectNN~\cite{uy2019scanobjectnn} variants (OBJ\_ONLY and OBJ\_BG: 2,309 /
581 objects; PB\_T50\_RS: 11,416 / 2,882; 15 classes) with all 2,048 points per object, and ModelNet40~\cite{wu2015modelnet}
(9,843 / 2,468 models, 40 classes) with the 1,024 points per model that the 3D methods receive. We report
the test OA of the last epoch of the fixed schedule, without test-time voting, as the mean of three
seeds. Since ScanObjectNN has no validation set, the encoding, point size and backbone were chosen by
5-fold CV on the OBJ\_BG training set (not on PB\_T50\_RS, whose training set holds several perturbed
copies of each object) and on the ModelNet40 training set.

\paragraph{Rendering.}
As for trees, 8 side views and rings of 8 views at 20°, 45° and 70°, but square ($224{\times}224$),
since objects are not tall; with 1--2 thousand points each point is drawn as a disc. For depth, whose
opposite views differ, the side views cover 360°. Head and training as for trees; the ModelNet40 head
uses dropout 0.3.

\begin{table}[t]
  \centering\footnotesize
  \setlength{\tabcolsep}{3pt}
  \begin{tabular}{llccc}
    \toprule
    backbone & encoding & radius & CV & test \\
    \midrule
    ViT-L & density & 0 & 90.5 & 86.9 $\pm$ 0.2 \\
    ViT-L & density & 1 & 90.9 & 86.7 $\pm$ 0.5 \\
    ViT-L & density & 2 & 89.9 & 85.1 $\pm$ 0.1 \\
    ViT-L & density & 4 & 88.2 & 83.0 $\pm$ 0.2 \\
    ViT-L & depth & 1 & \textbf{91.2} & 88.0 $\pm$ 0.3 \\
    ViT-L & depth & 4 & 91.1 & 88.3 $\pm$ 0.6 \\
    ViT-L & EDL & 1 & 88.6 & 85.0 $\pm$ 0.5 \\
    ViT-L & density/depth/EDL & 1 & 90.9 & 88.3 $\pm$ 0.8 \\
    \midrule
    ViT-7B & density & 1 & 92.6 & 90.3 $\pm$ 0.2 \\
    ViT-7B & depth & 1 & \textbf{93.1} & 91.3 $\pm$ 0.5 \\
    ViT-7B & density/depth/EDL & 1 & 92.6 & 91.3 $\pm$ 0.4 \\
    \bottomrule
  \end{tabular}
  \caption{ScanObjectNN OBJ\_BG: OA of 5-fold CV on the training set (seed 0, the number used to choose)
  and on the test set (mean $\pm$ SD of 3 seeds), by encoding and point radius in pixels.}
  \label{tab:supp_sonn}
\end{table}

\paragraph{Choices.}
\Cref{tab:supp_sonn}: density needs small points, because larger discs blur the views, while depth
is insensitive to point size and 1--2 points better; a three-channel density/depth/EDL image is no
better than depth. CV picks depth for both backbones, as on ModelNet40, where it is ahead of density by a
small margin (CV 93.5 against 93.3 for ViT-7B). On ModelNet40 a linear SVM on the mean and max of the view
features gives 92.6 OA for ViT-7B with depth, within half a point of the head.

\paragraph{ReCon on trees.}
ReCon's~\cite{qi2023recon} released ShapeNet-pretrained checkpoint was fully fine-tuned on TreeScanPL
genus with its own ScanObjectNN recipe: 2,048 points per tree by farthest-point sampling, normalised to
the unit sphere, AdamW with lr $2\cdot10^{-5}$ (head $10\times$), 300 epochs with 10 warm-up epochs,
batch 32, rotation about the vertical axis, cross-entropy, last epoch, \Plot{} folds, one seed. It
reaches 56.2 / 84.9 with macro-F1 57.4 and fits the training trees almost perfectly. Its sparse input works against it: views rendered from
the same 2,048 points per tree bring the frozen ViT-L down to 60.6 \bacc{} (\cref{tab:supp_subsample}),
4 points above ReCon.

\section{Gallery}
\label{supp:gallery}

\begin{figure*}[t]
  \centering
  \includegraphics[width=\textwidth]{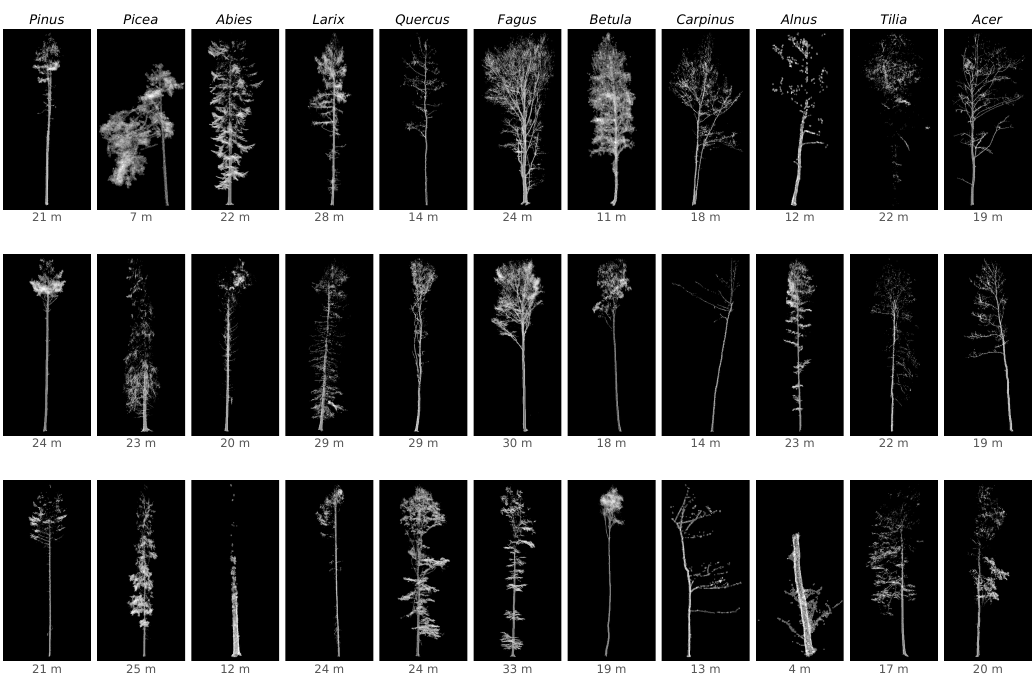}
  \caption{Three random TreeScanPL trees per genus, each as the side view that the model receives
  ($448{\times}224$ density), with the tree height. Each view is scaled to fit its tree.}
  \label{fig:supp_gallery}
\end{figure*}

\begin{figure*}[t]
  \centering
  \includegraphics[width=\textwidth]{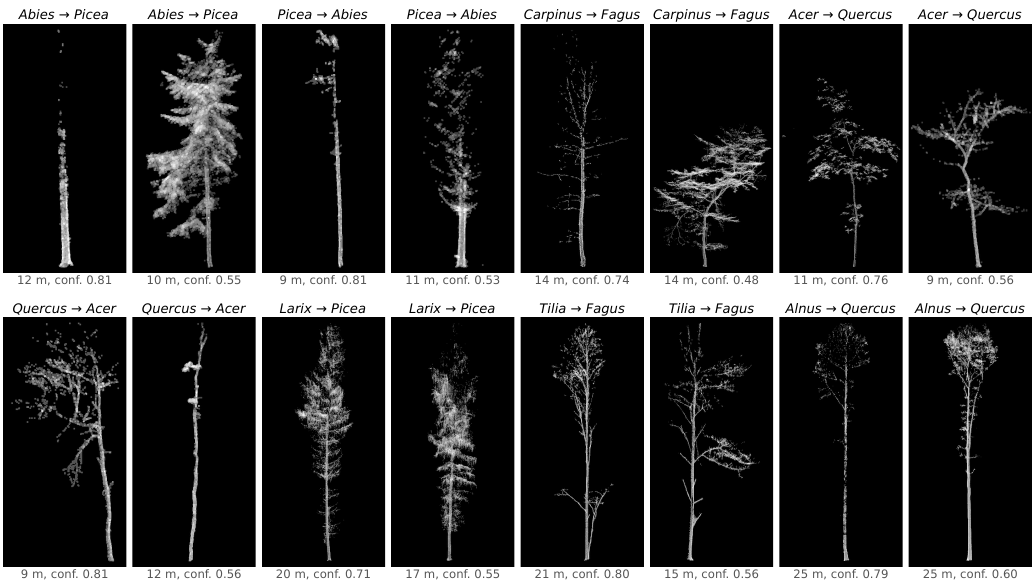}
  \caption{Misclassified trees of the eight most frequent confusions, ViT-7B, \Plot{} protocol, seed 0:
  true $\to$ predicted genus, tree height and the softmax confidence of the final head (which label
  smoothing keeps below one). For each confusion, the most confident error and one of median confidence.}
  \label{fig:supp_failures}
\end{figure*}

\Cref{fig:supp_gallery} shows the input of the model for three random trees of each genus, and
\cref{fig:supp_failures} typical errors. The gallery also shows the range of scan quality in
TreeScanPL: some trees are captured as little more than a stem, or their crown is occluded by
neighbours, and cannot be identified from the scan alone. Many errors are of this kind (the
\emph{Abies} and \emph{Quercus} with sparse crowns); others confuse genera of similar architecture, such
as the conifers \emph{Abies}, \emph{Picea} and \emph{Larix}, or the broadleaves \emph{Carpinus} and
\emph{Fagus}, mostly among small and suppressed trees.

\end{document}